\documentclass[11pt,a4paper,copyright,frontis-thu]{frontis}
\uselogo{}
\fvlogodividerfalse
\fvtitlecentertrue

\usepackage{amsmath,amssymb,booktabs,tabularx,array,graphicx}
\usepackage{microtype,wrapfig,float}
\usepackage{tikz,fontawesome5,etoolbox}
\usepackage[sort&compress]{natbib}

\definecolor{resultKimi}{HTML}{174A7E}
\definecolor{resultGLM}{HTML}{59377D}
\definecolor{resultDS}{HTML}{80400F}

\hypersetup{
  colorlinks=true,
  linkcolor=frontisblue,
  citecolor=frontisblue,
  urlcolor=frontisblue,
  pdftitle={Evidence-Driven Discovery Loops for AI-Train-AI: From Trials to Better Decisions},
  pdfauthor={Yu Fu, Weizhi Wang, Che Jiang, Yuru Wang, Junlin Yang, Bowen Zhou, Kaiyan Zhang}
}

\newcommand{\method}{\textsc{OEC}}
\newcommand{\discovery}{\textsc{EDL}}

\newcommand{\E}{\mathbb{E}}
\newcommand{\ind}{\mathbb{I}}
\newcolumntype{Y}{>{\raggedright\arraybackslash}X}
\newcommand{\paperfigure}[5][t]{%
  \begin{figure}[#1]
  \centering
  \IfFileExists{figures/#2.pdf}{\includegraphics[width=\linewidth]{figures/#2.pdf}}{%
    \fbox{\begin{minipage}[c][#3][c]{0.94\linewidth}\centering
      \textbf{Figure placeholder}\par\smallskip
      {\small #4}\par\smallskip
      {\footnotesize\texttt{figures/\detokenize{#2}.pdf}}
    \end{minipage}}}
  \caption{#5}\label{fig:#2}
  \end{figure}}

\definecolor{badgebg}{HTML}{E5F6F8}
\definecolor{badgeborder}{HTML}{8DCFD6}
\definecolor{nbboxa}{HTML}{CFE0F3}   % subfigure demo fills
\definecolor{nbboxb}{HTML}{FBDDB8}

\newcommand{\badgeicon}[1]{\makebox[1.0em][c]{#1}}

\newcommand{\buildbadge}[2]{% #1 = icon, #2 = label
\tikz[baseline=(t.base)]{
  \node[
    fill=badgebg,
    draw=badgeborder,
    rounded corners=4pt,
    minimum height=20pt,
    inner xsep=6pt,
    inner ysep=2pt
  ] (t) {%
    {\fontfamily{ppl}\selectfont\small\strut
      \badgeicon{#1}\kern0.35em #2}%
  };
}%
}

\newsavebox{\badgeProj}
\newsavebox{\badgeGH}
\newsavebox{\badgeHF}

\savebox{\badgeProj}{%
\buildbadge{\textcolor{black}{\faGlobe}}{Project}%
}
\savebox{\badgeGH}{%
\buildbadge{\textcolor{black}{\faGithub}}{GitHub}%
}
\savebox{\badgeHF}{%
\buildbadge{%
  \raisebox{-0.05em}{\includegraphics[height=0.85em]{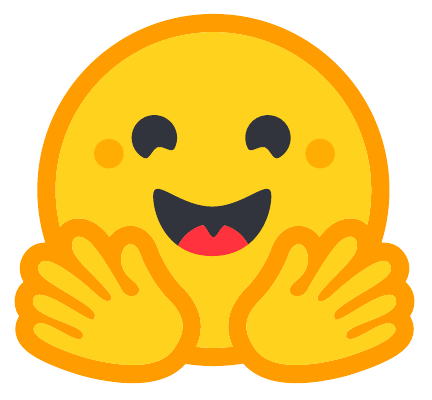}}%
}{HuggingFace}%
}

\newcommand{\badgerow}{%
\makebox[\linewidth][c]{%
  \href{https://github.com/FrontisAI/OpenRSI}{\usebox{\badgeGH}}\hspace{0.65em}%
  \href{https://huggingface.co/datasets/Rich740804/EDL-MLE-Lite-Trajectories}{\usebox{\badgeHF}}%
}%
}

\setheadertext{Evidence-Driven Discovery Loops}
\renewcommand{\titlefont}{\color{black}\normalfont\bfseries\fontsize{19}{22}\selectfont}

\title{Evidence-Driven Discovery Loops for AI-Train-AI:\\From Trials to Better Decisions}
\usepackage{refcount}
\ExplSyntaxOn
\seq_new:N \g_edl_footer_notes_seq
\RenewDocumentCommand{\footnote}{m}{
  \refstepcounter{footnote}
  \label{edl-note-page-\thefootnote}
  \textsuperscript{\hyperlink{edl-note-\thefootnote}{\thefootnote}}
  \seq_gput_right:Nx \g_edl_footer_notes_seq
    { {\thefootnote}{\exp_not:n{#1}} }
}
\cs_new_protected:Npn \edl_footer_note:nn #1#2 {
  \int_compare:nNnT {\getpagerefnumber{edl-note-page-#1}} = {\value{page}} {
    \hypertarget{edl-note-#1}{\textsuperscript{#1}}#2\par
  }
}
\cs_new_protected:Npn \edl_footer_notes: {
  \begin{minipage}[t]{\dimexpr\textwidth-2em\relax}
  \normalfont\fontsize{8}{10}\selectfont\raggedright
  \seq_map_inline:Nn \g_edl_footer_notes_seq {\edl_footer_note:nn ##1}
  \end{minipage}
}
\ExplSyntaxOff
\fancypagestyle{firststyle}{%
  \fancyhead{}%
  \fancyfoot{}%
  \fancyfoot[L]{\copyrightext}}

\patchcmd{\fvtitleband}{\vskip24pt}{\vskip10pt}{}{\PackageError{edl}{Title-band patch failed}{}}
\patchcmd{\maketitle}{\vskip11pt}{\vskip7pt}{}{\PackageError{edl}{Title-spacing patch failed}{}}
\patchcmd{\abscontent}{\setlength{\fboxsep}{14pt}}{\setlength{\fboxsep}{10pt}}{}{\PackageError{edl}{Abstract-padding patch failed}{}}

\author{%
  \mbox{Yu Fu\textsuperscript{1,2,$*$},
  Weizhi Wang\textsuperscript{1,3,$*$},
  Che Jiang\textsuperscript{1,3},
  Yuru Wang\textsuperscript{1,3},
  Junlin Yang\textsuperscript{3},
  Bowen Zhou\textsuperscript{3},
  Kaiyan Zhang\textsuperscript{1,$\dagger$}}%
  \\ {\rule{0pt}{1.4em}\normalfont\bfseries\fontsize{9.5}{12}\selectfont
    \mbox{\textsuperscript{1}Horizon Research, Frontis.AI\quad
    \textsuperscript{2}Zhejiang University\quad
    \textsuperscript{3}Tsinghua University}}%
  \\ {\rule{0pt}{1.25em}\normalfont\fontsize{9}{11}\selectfont
    \textsuperscript{$*$}Core authors\quad
    \textsuperscript{$\dagger$}Corresponding author}%
  \\ \rule{0pt}{2.1em}\badgerow}

\renewcommand{\absfont}{\linespread{1}\fontsize{10}{12}\selectfont}
\makeatletter
\gdef\theabstract{An emerging frontier of automated AI research is AI-train-AI, in which agents autonomously propose, implement, and evaluate machine learning solutions within a closed discovery loop. These experiments consume substantial resources and often fail or yield marginal gains. Under a limited budget, final solution quality depends on choosing when to refine or combine implementations and which candidates to build on. Trial-derived meta signals about improvement, failure, and cost can improve numerical source selection, yet their supporting evidence remains only partially used in experiment design. We introduce the Evidence-Driven Discovery Loop (EDL) to use these signals more fully by coupling evidence organization with operation-aware inspection and experiment construction. Its outer loop captures successful and failed trials, deterministically organizes implementations by algorithmic direction, and links modification intents to evaluated outcomes. Its inner agentic policy, Operation-aware Evidence Control (OEC), uses compact direction cards and operation-level meta signals to decide which histories and code to inspect. The acquired evidence jointly informs operations, source roles, modification plans, and execution allocations, which can be revised before commitment. Both levels serve final solution quality within a budget that accounts for decision and execution costs. Successful and failed attempts update the evidence available to later decisions, making trial and error cumulative without changing controller parameters. Experiments on machine learning engineering tasks show strong solution quality across three model backbones, and NatureBench Lite results extend the comparison to scientific algorithm development. Selected component interventions characterize organization, action control, and evidence acquisition. Further results cover nanoGPT optimizer development and EDL-guided Claude Code on AI4AI-Bench.
}
\makeatother

\begin{document}
\maketitle
\enlargethispage{12pt}

\begingroup
\setlength{\textfloatsep}{8pt plus 2pt minus 2pt}
\begingroup
\setlength{\intextsep}{2pt}
\captionsetup{font=small,skip=4pt}
\begin{figure}[H]
\centering
\includegraphics[width=\linewidth]{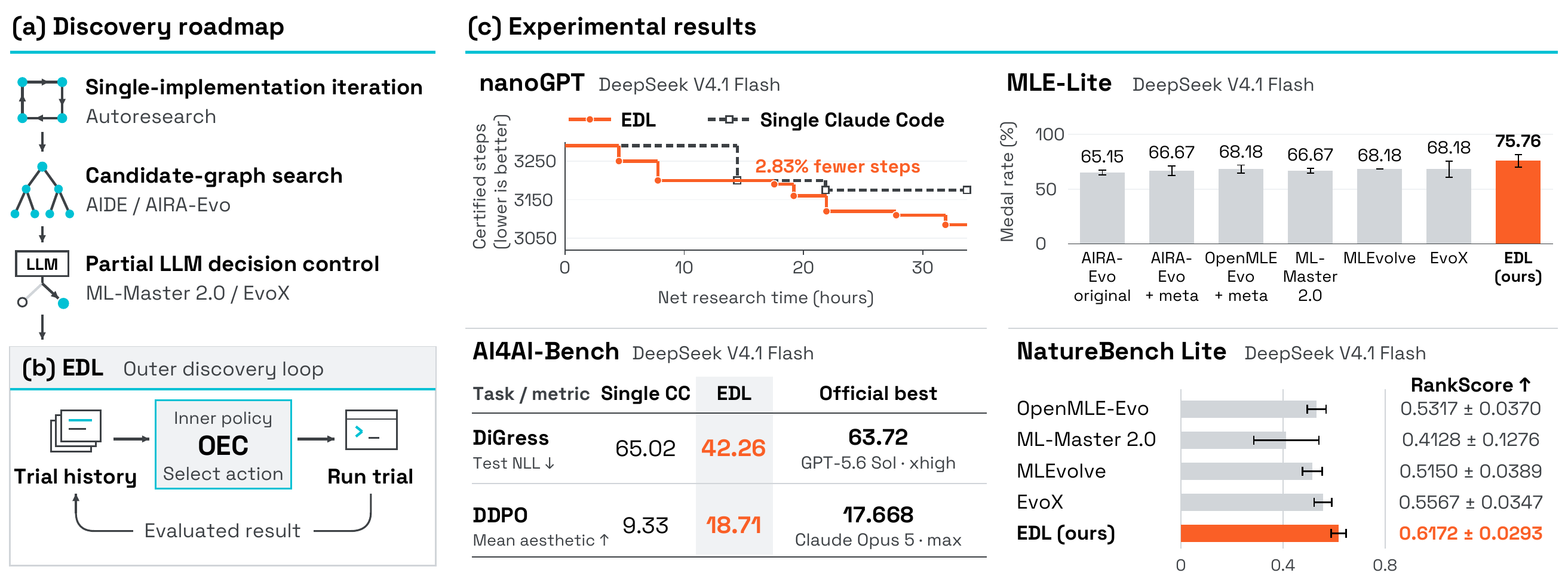}
\caption{\textbf{(a)} Discovery loops progress from refining one implementation to searching over candidates and using an LLM to guide selected decisions. Representative works are listed beneath each stage.
\textbf{(b)} EDL organizes trial outcomes. Its inner policy, OEC, inspects this evidence to choose the next experiment.
\textbf{(c)} DeepSeek V4.1 Flash results across four benchmarks. The nanoGPT trajectories span 33.7 hours. Error bars show one standard deviation across three searches per task.}
\label{fig:discovery_roadmap_abc_kimi_oec_gap_frontis}
\end{figure}
\endgroup
\section{Introduction}
\label{sec:intro}
Recursive self-improvement (RSI) requires AI systems that can build and improve
AI, including its learning algorithms \citep{yang2026frontisma1}.
Machine learning (ML) engineering provides measurable feedback for studying
this capability \citep{huang2024mlagentbench,chan2024mle}.
We study \emph{AI-train-AI}: agents propose, implement, and evaluate ML
solutions \citep{lu2024scientist}. Each trial consumes time for implementation,
training, evaluation, and repair. Under a limited budget, the central question
is how to turn these costly trials into useful progress: \emph{reaching good
solutions sooner and obtaining better solutions within the same time}.

Tree and graph search organize alternative implementations
\citep{jiang2025aide,toledo2025aira,yang2026frontisma1}; history-informed
planning and strategy adaptation further guide exploration
\citep{du2026mlevolve,zhu2026mlmaster,liu2026evox}.
The remaining challenge is to connect accumulated evidence to the specific
experiment being considered. A strong implementation need not be the most
productive source for further development \citep{katona2021evolvability},
and individually reliable sources may be incompatible when combined.
Compact \emph{meta signals} summarize outcomes and costs, but their usefulness
depends on the intended operation. Choosing what to try next requires
interpreting these signals together with the changes, failures, and code behind them.

We introduce the \emph{Evidence-Driven Discovery Loop} (\discovery), which
couples evidence construction across experiments with evidence use within
each decision (Figures~\ref{fig:discovery_roadmap_abc_kimi_oec_gap_frontis} and~\ref{fig:overview}).
The outer loop preserves successful and failed trials, organizes them by
algorithmic direction, and links intended changes to outcomes.
The inner policy, \emph{Operation-aware Evidence Control} (\method), actively
inspects this evidence to jointly decide what to attempt and which sources
to use. Retrieved evidence can revise both the proposed change and its sources
before execution; the outcome then informs subsequent decisions.
Both levels serve final solution quality under a shared budget for decision
and execution costs, without updating controller parameters.

We make three contributions. \textbf{(1) Diagnosing meta signals for source selection.}
Search frameworks derive many meta signals from past trials. Our study of 13
source-selection configurations highlights the difficulty of deciding which signals
matter for a given operation and how they should guide the next experiment
(Appendix~\ref{app:evidence}). \textbf{(2) Evidence-driven experiment design.}
\method\ uses operation-level meta signals to choose which trial histories and
code to inspect before committing to an experiment. \textbf{(3) More effective budgeted AI-train-AI.}
On MLE-Lite, \discovery\ improves Human Rank by 0.019--0.037 over the strongest
baselines across three backbones. With Kimi, it matches the strongest baseline's
12-hour validation-derived medal rate by six hours. In component interventions,
joint operation/source selection produces 50.7\% more improvements over the
current best solution with 14.1\% fewer attempts than fixed numerical routing.
Further experiments extend \discovery\ to nanoGPT optimizer development and
integrate \discovery\ with Claude Code on eight AI4AI-Bench tasks.

\section{Related Work}
\label{sec:related}
\paragraph{Search in ML engineering.}
Auto-WEKA and auto-sklearn optimize predefined model and hyperparameter spaces \citep{thornton2013autoweka,feurer2015autosklearn}.
LLM agents construct executable pipelines: SELA uses Monte Carlo tree search
\citep{chi2024sela}, AIDE searches implementation trees \citep{jiang2025aide},
and AIRA-Evo adds recombination \citep{toledo2025aira}.
DS-Agent reuses external cases \citep{guo2024dsagent}; MLEvolve and ML-Master 2.0
support history-informed planning through pipeline graphs and cognitive caches
\citep{du2026mlevolve,zhu2026mlmaster}.

\paragraph{Reflection and evidence-guided decisions.}
Reflexion stores verbal feedback for subsequent trials \citep{shinn2023reflexion},
and LATS combines reflection with tree search \citep{zhou2024lats}.
ReEvo and GEPA use reflective feedback to evolve heuristics and prompts,
respectively \citep{ye2024reevo,agrawal2025gepa}.
Gome proposes updates through diagnostic reasoning and shares successes
across parallel traces \citep{zhang2026gome}.
MARS combines comparative reflection, modular implementation, and
budget-aware MCTS \citep{chen2026mars}.
Research Preference Models rank candidates from plans, code, and results
\citep{foster2026rpm}.

\paragraph{Evolutionary and hierarchical discovery.}
Evolution through Large Models uses LLMs as program mutation operators
\citep{lehman2022elm}; FunSearch combines program generation with evaluation
\citep{romeraparedes2024funsearch}, as do AlphaEvolve and ShinkaEvolve
\citep{novikov2025alpha,lange2025shinka}.
MAP-Elites retains diverse high-quality solutions \citep{mouret2015map},
and adaptive operator selection uses historical operator rewards
\citep{fialho2010aos}. AI Scientist-v2 extends agentic tree search to
experimentation and paper generation \citep{yamada2025scientist}.
Two-level designs also exist: EvoX couples solution evolution with search-strategy
evolution \citep{liu2026evox}; LoongFlow plans from selected parents and lineage
feedback \citep{wan2025loongflow}. \discovery\ couples evidence construction
across trials with adaptive inspection within each decision, allowing evidence
to revise operations and sources together before execution.

\section{Preliminaries: Discovery Loops for ML Algorithm Development}
\label{sec:formulation}
\paragraph{The ML discovery loop.}
ML algorithm development is iterative: each proposed change is implemented,
trained, and evaluated, and the outcome guides the next change. In AI-train-AI, an agent runs
this loop over a space $\mathcal{X}$ of executable algorithms or pipelines.
For a fixed task, let $H_t$ denote the history before step $t$: implementations,
attempted changes, observed outcomes, and costs. A search policy $\pi$ maps
$H_t$ and the remaining budget $B_t=B-\sum_{s<t}c_s$ to the next experiment,
whose cost $c_t$ includes inspection and planning as well as implementation and
evaluation. The goal is the best final solution attainable within the budget:
\begin{equation}
 \max_{\pi}\;\E_{\pi}\!\left[U(\hat{x}_T)\right],
 \qquad \hat{x}_T=S(H_T),\qquad \sum_{t<T}c_t\leq B,
 \label{eq:search_objective}
\end{equation}
where $T$ is the stopping step, $S$ is a fixed validation-based selection rule
(with a default outcome if no valid candidate exists), and $U$ measures final
performance on held-out evaluation unavailable during search. Because
experiments are costly and often fail, final quality depends on how well $\pi$
turns past outcomes into the next decision.

\paragraph{Candidate-graph search: operations and sources.}
Existing systems often instantiate $\pi$ as search over a growing archive represented by a graph $G_t=(V_t,E_t)$. Each node stores an implementation $x_v\in\mathcal{X}$ together with its evaluation record, while edges record derivation or reference relations (Figure~\ref{fig:overview}, left). A single-implementation loop, such as autoresearch,\footnote{\url{https://github.com/karpathy/autoresearch}} forms the special case of a single path, whereas tree- and graph-based systems maintain multiple branches and may refine or combine earlier candidates \citep{jiang2025aide,toledo2025aira,yang2026frontisma1}.
Each expansion applies an operation to one or more source implementations. The operation determines how a new candidate is generated, while the sources determine which existing implementations it builds on or borrows from. We represent an experiment action as
\begin{equation}
 a_t=(o_t,P_t,h_t,b_t)\sim\pi(\cdot\mid H_t,B_t),
 \label{eq:action}
\end{equation}
where $o_t$ is the operation, $P_t$ specifies the sources and their roles, $h_t$ describes the intended modification, and $b_t$ gives the execution allocation.
The usefulness of a source depends on the intended operation and modification. A candidate suitable for further refinement may not be suitable for composition, and two individually strong candidates may still be difficult to combine. Existing systems often simplify these decisions by using per-candidate statistics $\phi_t(v)$ to define a numerical utility $u_t(v)=f(\phi_t(v))$ for source selection, while operation selection is handled separately \citep{jiang2025aide,toledo2025aira,yang2026frontisma1}. This separation does not capture how source value can depend on the operation being considered, nor does it use the reasons why earlier modifications succeeded or failed when specifying $h_t$.

\paragraph{Meta signals and search evidence.}
Existing systems often underuse information already produced during search.
A trial records more than a candidate score. It also records how the candidate
was produced, whether the attempt succeeded, and what it cost. We call compact
descriptors derived from these records \emph{meta signals}, with $\phi_t$
above as one example. These signals summarize the search state, while the
histories and code behind them preserve the context of earlier decisions and
outcomes. This information is useful when choosing $(o_t, P_t, h_t)$ jointly,
but much of it can be lost when source selection is reduced to a scalar utility.
Meta signals provide a compact entry point to the accumulated evidence.
Detailed records can then be inspected when more context is needed.
Section~\ref{sec:method} develops this idea into a search policy for deciding
the next experiment.

\endgroup
% Compact paragraph and float spacing in methods/evaluation; content is unchanged.
\begingroup
\setlength{\parskip}{3pt}
\setlength{\floatsep}{8pt plus 2pt minus 2pt}
\setlength{\textfloatsep}{10pt plus 2pt minus 2pt}
\setlength{\intextsep}{8pt plus 2pt minus 2pt}
\section{Methodology: Evidence-Driven Discovery Loop}
\label{sec:method}
The Evidence-Driven Discovery Loop (EDL) splits the search policy of Section~\ref{sec:formulation} into two levels (Figure~\ref{fig:overview}). The outer loop executes experiments and turns their records into reusable evidence. It does not decide which experiment to run next. The inner policy, Operation-aware Evidence Control (OEC), uses this evidence to construct and check a portfolio of experiment actions. Once committed, the portfolio returns to the outer loop for execution, and its outcomes update the evidence available to the next round. We detail the outer loop and inner policy in Sections~\ref{sec:outer-design} and~\ref{sec:inner-design}, respectively.

\paperfigure{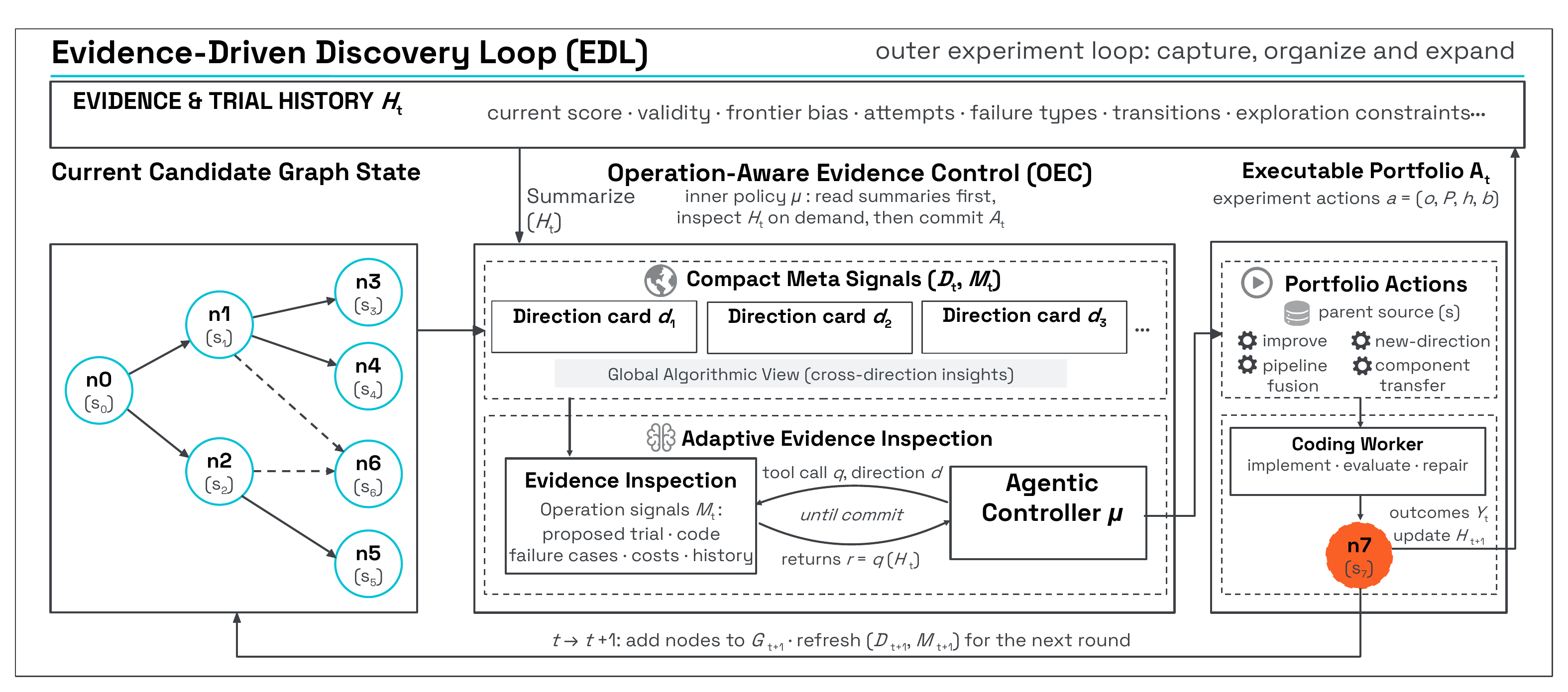}{5cm}
{Outer EDL experiment loop and inner OEC evidence-inspection cycle.}
{Evidence-Driven Discovery Loop (\discovery) with Operation-aware Evidence
Control (\method). The outer loop records
every trial in the history $H_t$ (top) and summarizes it into direction cards
$D_t$ and operation signals $M_t$. \method\ (center) reads these summaries, calls tools that
retrieve histories and exemplar code from $H_t$, and commits a portfolio $A_t$
of actions $a=(o,P,h,b)$ (right). Coding workers implement and evaluate each
action; outcomes $Y_t$ update $H_{t+1}$, expand the candidate graph $G_t$
(left), and refresh $(D_{t+1},M_{t+1})$ for the next round.}

\subsection{Outer Loop: Evidence Construction}
\label{sec:outer-design}

\paragraph{Decision-linked trial history.}
The outer loop runs the candidate graph search introduced in Section~\ref{sec:formulation}. It begins with several Draft attempts. In later rounds, it executes the actions committed by OEC in Section~\ref{sec:inner-design}. Debug remains an execution-level repair step rather than a controller decision.
Every trial is stored in the history $H_t$, referred to as the Journal in our implementation, whether the trial succeeds or fails. Each record is linked to the decision that produced it. It contains the operation, source roles, modification plan, execution status, score, and cost. This representation separates successful execution from improvement over the selected source and from improvement over the best solution found so far.

\paragraph{Compact meta signals.}
Reading the full history at every decision would be costly. EDL therefore summarizes $H_t$ deterministically at two levels:
\begin{equation}
(D_t, M_t)=\operatorname{Summarize}(H_t).
\label{eq:summaries}
\end{equation}
The direction cards $D_t$ group implementations into algorithmic directions using fixed rules applied to their code. The rules consider pipeline type, model families, and ensembling (Appendix~\ref{app:deterministic-evidence}). The grouping provides a structured index for navigation.
Each direction card reports its best valid exemplar, attempt and failure counts, runtime information, repair recovery, recent outcomes, and the latest controller proposal together with its result. The operation signals $M_t$ summarize execution success, improvement frequency, and cost for each operation. Grouping by direction keeps the initial controller context compact as the archive grows.
These summaries are deliberately lossy. They serve as an index into $H_t$, not as a replacement for the underlying records. Directions also define the units from which OEC selects sources. A selected direction resolves to its current exemplar. The summaries therefore provide the initial search view from which OEC can construct a portfolio and decide where more detailed inspection is needed.

\subsection{Inner Policy: Operation-aware Evidence Control}
\label{sec:inner-design}
OEC instantiates the search policy $\pi$ of Equation~\ref{eq:action} as an LLM-driven controller. In each round, it starts from $(D_t,M_t)$, inspects selected parts of $H_t$ when needed, and constructs a portfolio of experiment actions for the outer loop. Unlike the factorized rules described in Section~\ref{sec:formulation}, OEC does not choose an operation independently of a score-based source distribution. Its operation, source, and modification choices are conditioned jointly on the evidence acquired during planning.

\paragraph{Portfolio decision object.}
The output of each planning round is a portfolio $A_t$, an ordered list of experiment actions:
\[
A_t=(a_{t,1},\ldots,a_{t,m}).
\]
Each action $a$ specifies one proposed experiment:
\begin{equation}
a=(o,P,h,b), \qquad P=((d_j,\rho_j))_{j=1}^{k}, \qquad h=(\eta,\Delta,K,C,p).
\label{eq:portfolio-output}
\end{equation}
Thus, $A_t$ is the decision for the current planning round, while each $a_{t,i}$ is an individual action within that portfolio.
After initialization, OEC selects an operation $o$ for each proposed experiment. \emph{Improve} modifies one declared component of a single primary source. \emph{Component transfer} adapts a component from a donor direction for use in the primary implementation. \emph{Pipeline fusion} combines two or three sources at the prediction interface. A \emph{new-direction} action introduces a model family not represented in $D_t$. OEC can also stop or defer the search without committing a portfolio.
The source specification $P$ identifies the directions used by the action and assigns each a role $\rho_j$. Each selected direction $d_j\in D_t$ resolves to its current exemplar $x_{d_j}$. The modification plan $h$ describes what the coding worker should implement. The mechanism $\eta$ and target component $\Delta$ define the intended change. $K$ records what should be preserved, $C$ specifies implementation checks, and $p$ provides optimization instructions. For a transfer, the plan identifies the donor component, explains how it should be adapted, and records the interfaces that need to be checked. Finally, $b\in\{1,2\}$ specifies the number of independent implementations requested for the same intent. A portfolio contains at most five execution slots in total, so $\sum_{i=1}^{m} b_{t,i}\leq 5$.
The portfolio is the object that OEC constructs during the inner loop. Evidence queries can change its actions, sources, or modification plans before commitment, while subsequent checks determine whether the resulting portfolio is admissible for execution.

\paragraph{Controller objective.}\label{sec:two-level}
The controller policy $\mu$ governs evidence acquisition, portfolio construction, and commitment under the objective in Equation~\ref{eq:search_objective}. Reasoning and evidence access incur controller cost $c_s^{\mathrm{ctrl}}$, while implementation, repair, and evaluation incur execution cost $c_s^{\mathrm{exec}}$; both draw from the remaining budget $B_t$. Each committed portfolio must satisfy $A_s\in F_s$, where $F_s$ denotes the portfolios admissible at step $s$. OEC implements $\mu$ through LLM inference.

\paragraph{Adaptive portfolio construction.}
At planning step $\ell$, the controller observes
\[
z_{t,\ell}
=
(\tau,B_t,D_t,M_t,T_{t,\ell}),
\]
where $\tau$ is the task and $T_{t,\ell}$ is the planning trace so far: the conversation, previous evidence queries, returned records, and feedback from earlier checks. The initial state $z_{t,0}$ contains the compact summaries from Equation~\ref{eq:summaries} but not the full history.
To construct a portfolio, the controller can retrieve evidence, check a proposal, or submit it for reservation:
\begin{equation}
u_{t,\ell}
\sim
\mu(\cdot\mid z_{t,\ell}),
\qquad
u_{t,\ell}
\in
Q_{\mathrm{ev}}
\cup
Q_{\mathrm{chk}}
\cup
\{\operatorname{Reserve}(A)\}.
\label{eq:agentic-policy}
\end{equation}
When a planning action $q$ retrieves evidence, checks a portfolio, or seeks commitment unsuccessfully, the controller receives
\[
r=q(H_t,z_{t,\ell}),
\]
and adds the action and response to its trace,
\[
T_{t,\ell+1}
=
T_{t,\ell}\Vert(q,r).
\]
The response can guide the next query, prompt revisions to the portfolio, or change which portfolios are admissible. The experiment policy thus depends on the evidence gathered throughout planning rather than on a fixed evidence bundle.
When considering a change to a direction, OEC can trace earlier modification plans to their baselines, gains, failures, repairs, and execution costs. It can focus on recent attempts or include trials in which the direction served as a primary implementation, donor, or other source, as well as trials that produced it.
If a transfer yielded no improvement, for example, OEC may reconsider the mechanism or the choice of donor. It can read the current exemplar code to judge whether a proposed change is feasible or whether a donor component fits the primary implementation. The exemplar record identifies the node, gives its score and runtime, and tracks whether the controller has read the code in full. After an execution failure, OEC may instead look for similar failures and examine how they were repaired. The prompt and limits are shown in Appendices~\ref{app:oec-prompt}--\ref{app:oec-limits}.

\paragraph{Portfolio checks and commitment.}
A portfolio $A$ can be committed exactly when $A\in F_{t,\ell}$, where $F_{t,\ell}$ is the set of portfolios admissible at the current planning step. Each action must meet the requirements for its operation, and the controller must have read the full code of every existing source it selects. For a new direction, OEC checks whether the proposed model family is supported and whether it overlaps with a family already explored. For pipeline fusion, it uses the number of sources and their combined code size to estimate execution risk before commitment.
Each action must have a distinct experimental intent. To request independent implementations of the same intent, the controller sets $b$ for that action. If the portfolio falls short of a requirement, OEC receives feedback identifying the violation. It can revise the operation, source roles, or proposed mechanism, or gather more evidence before trying again. Once committed, the portfolio is fixed for execution in the current round.

\paragraph{Portfolio execution and feedback.}
After commitment, control returns to the outer loop. The execution slots allocated by $A_t$ are executed sequentially. Each resulting outcome in $Y_t$ is linked to the action that produced it. The history, summaries, and remaining budget are then updated:
\begin{equation}
H_{t+1}
=
\operatorname{Update}(H_t,A_t,Y_t),
\quad
(D_{t+1},M_{t+1})
=
\operatorname{Summarize}(H_{t+1}),
\quad
B_{t+1}
=
B_t-c_t^{\mathrm{ctrl}}-c_t^{\mathrm{exec}}.
\label{eq:loop-update}
\end{equation}
The refreshed summaries form the initial state for the next planning round. Each direction card now records the outcome of the latest relevant controller proposal, while history queries expose the more detailed decision and outcome record behind that summary.
Both successful and failed experiments therefore change the evidence available to later decisions. The discovery loop adapts through this accumulated history without updating the controller parameters. Appendix~\ref{app:execution} summarizes the complete execution cycle.

\section{Experiments}
\label{sec:experiments}
Across ML engineering and scientific algorithm development, we measure final performance, progress over time, and how often experiments improve the best solution found so far. Component interventions examine the costs and benefits of evidence use. A supporting study of 13 operation--signal configurations diagnoses the information available in trial history (Appendix~\ref{app:diagnostic-experiments}).

\subsection{Experiment Setting}
\label{sec:experiment-setting}

\paragraph{Benchmarks and environments.}
We use MLE-Lite, a 22-task subset of MLE-bench \citep{chan2024mle}, and NatureBench Lite, a ten-task subset of NatureBench \citep{wang2026naturebench}.
For MLE-Lite, candidate programs run in execution sandboxes with six vCPUs and one RTX 4090, with approximately 12\,GiB of GPU memory allocated per task. Each trajectory has a 12-hour cumulative sandbox budget and an 18-hour model-plus-sandbox budget.
We report \emph{submission rate}, the fraction of task runs with valid final submissions; \emph{medal rate}, the fraction earning any medal; and \emph{Human Rank} ($1-\mathrm{Grade}$), normalized performance relative to the task's human leaderboard. All three are higher-is-better.
For NatureBench Lite, candidate programs run in Docker containers on a shared pool of seven RTX 3090 GPUs (24\,GB each) and one A800 (80\,GB). Each task has four hours of effective search; evaluation uses the best valid score obtained for that task.
We report \emph{RankScore}, the mean normalized task rank, and fractions exceeding the reference (\emph{M-SOTA}, $g>0$) or improving on it by more than 10\% (\emph{S-SOTA}, $g>0.1$).
Task lists and evaluation details appear in Appendix~\ref{app:evaluation-protocol}.

\begin{table}[!t]
\centering
\caption{MLE-Lite results for submission rate, medal rate, and Human Rank (all $\uparrow$), computed from 22 tasks $\times$ 3 search epochs (66 task runs) per model--harness configuration. Metrics are aggregated over 22 tasks within each epoch and averaged across three epochs; $\pm$ denotes the SD across epochs where reported. Kimi / GLM / DS denote Kimi K2.6 / GLM 5.2 / DeepSeek-V4.1-Flash. Bold: best per model.}
\label{tab:main}
\fontsize{8}{10}\selectfont
\setlength{\tabcolsep}{1.15pt}
\renewcommand{\arraystretch}{1.04}
\begin{tabularx}{\linewidth}{@{}Y*{9}{c}@{}}
\toprule
Harness / variant & \multicolumn{3}{c}{Sub. rate (\%) $\uparrow$} & \multicolumn{3}{c}{Medal rate (\%) $\uparrow$} & \multicolumn{3}{c}{Human Rank $\uparrow$} \\
\cmidrule(lr){2-4}\cmidrule(lr){5-7}\cmidrule(lr){8-10}
 & \textcolor{resultKimi}{Kimi} & \textcolor{resultGLM}{GLM} & \textcolor{resultDS}{DS} & \textcolor{resultKimi}{Kimi} & \textcolor{resultGLM}{GLM} & \textcolor{resultDS}{DS} & \textcolor{resultKimi}{Kimi} & \textcolor{resultGLM}{GLM} & \textcolor{resultDS}{DS} \\
\midrule
AIRA-Evo (original) & \textcolor{resultKimi}{97.0} & \textcolor{resultGLM}{98.5} & \textcolor{resultDS}{98.5} & \textcolor{resultKimi}{\mbox{50.00{\fontsize{6}{7}\selectfont\,$\pm$\,3.71}}} & \textcolor{resultGLM}{\mbox{57.58{\fontsize{6}{7}\selectfont\,$\pm$\,4.29}}} & \textcolor{resultDS}{\mbox{65.15{\fontsize{6}{7}\selectfont\,$\pm$\,2.14}}} & \textcolor{resultKimi}{\mbox{0.690{\fontsize{6}{7}\selectfont\,$\pm$\,0.038}}} & \textcolor{resultGLM}{\mbox{0.698{\fontsize{6}{7}\selectfont\,$\pm$\,0.012}}} & \textcolor{resultDS}{\mbox{0.804{\fontsize{6}{7}\selectfont\,$\pm$\,0.030}}} \\
AIRA-Evo (meta signals) & \textcolor{resultKimi}{93.9} & \textcolor{resultGLM}{\textbf{100.0}} & \textcolor{resultDS}{98.5} & \textcolor{resultKimi}{\mbox{51.52{\fontsize{6}{7}\selectfont\,$\pm$\,7.73}}} & \textcolor{resultGLM}{\mbox{60.61{\fontsize{6}{7}\selectfont\,$\pm$\,4.29}}} & \textcolor{resultDS}{\mbox{66.67{\fontsize{6}{7}\selectfont\,$\pm$\,4.29}}} & \textcolor{resultKimi}{\mbox{0.686{\fontsize{6}{7}\selectfont\,$\pm$\,0.085}}} & \textcolor{resultGLM}{\mbox{0.717{\fontsize{6}{7}\selectfont\,$\pm$\,0.038}}} & \textcolor{resultDS}{\mbox{0.812{\fontsize{6}{7}\selectfont\,$\pm$\,0.011}}} \\
\mbox{OpenMLE-Evo (meta signals)} & \textcolor{resultKimi}{\textbf{98.5}} & \textcolor{resultGLM}{89.4} & \textcolor{resultDS}{98.5} & \textcolor{resultKimi}{\mbox{66.67{\fontsize{6}{7}\selectfont\,$\pm$\,5.67}}} & \textcolor{resultGLM}{\mbox{\textbf{62.12}{\fontsize{6}{7}\selectfont\,$\pm$\,5.67}}} & \textcolor{resultDS}{\mbox{68.18{\fontsize{6}{7}\selectfont\,$\pm$\,3.71}}} & \textcolor{resultKimi}{\mbox{0.786{\fontsize{6}{7}\selectfont\,$\pm$\,0.029}}} & \textcolor{resultGLM}{\mbox{0.707{\fontsize{6}{7}\selectfont\,$\pm$\,0.027}}} & \textcolor{resultDS}{\mbox{0.838{\fontsize{6}{7}\selectfont\,$\pm$\,0.039}}} \\
ML-Master 2.0 & \textcolor{resultKimi}{97.0} & \textcolor{resultGLM}{89.4} & \textcolor{resultDS}{\textbf{100.0}} & \textcolor{resultKimi}{\mbox{51.52{\fontsize{6}{7}\selectfont\,$\pm$\,5.67}}} & \textcolor{resultGLM}{\mbox{56.06{\fontsize{6}{7}\selectfont\,$\pm$\,5.67}}} & \textcolor{resultDS}{\mbox{66.67{\fontsize{6}{7}\selectfont\,$\pm$\,2.14}}} & \textcolor{resultKimi}{\mbox{0.733{\fontsize{6}{7}\selectfont\,$\pm$\,0.019}}} & \textcolor{resultGLM}{\mbox{0.708{\fontsize{6}{7}\selectfont\,$\pm$\,0.057}}} & \textcolor{resultDS}{\mbox{0.830{\fontsize{6}{7}\selectfont\,$\pm$\,0.014}}} \\
MLEvolve & \textcolor{resultKimi}{95.5} & \textcolor{resultGLM}{90.9} & \textcolor{resultDS}{98.5} & \textcolor{resultKimi}{\mbox{65.15{\fontsize{6}{7}\selectfont\,$\pm$\,2.14}}} & \textcolor{resultGLM}{\mbox{56.06{\fontsize{6}{7}\selectfont\,$\pm$\,2.14}}} & \textcolor{resultDS}{\mbox{68.18{\fontsize{6}{7}\selectfont\,$\pm$\,0.00}}} & \textcolor{resultKimi}{\mbox{0.778{\fontsize{6}{7}\selectfont\,$\pm$\,0.022}}} & \textcolor{resultGLM}{\mbox{0.710{\fontsize{6}{7}\selectfont\,$\pm$\,0.021}}} & \textcolor{resultDS}{\mbox{0.828{\fontsize{6}{7}\selectfont\,$\pm$\,0.014}}} \\
EvoX & \textcolor{resultKimi}{97.0} & \textcolor{resultGLM}{83.3} & \textcolor{resultDS}{\textbf{100.0}} & \textcolor{resultKimi}{\mbox{60.61{\fontsize{6}{7}\selectfont\,$\pm$\,5.67}}} & \textcolor{resultGLM}{\mbox{53.03{\fontsize{6}{7}\selectfont\,$\pm$\,2.14}}} & \textcolor{resultDS}{\mbox{68.18{\fontsize{6}{7}\selectfont\,$\pm$\,7.42}}} & \textcolor{resultKimi}{\mbox{0.771{\fontsize{6}{7}\selectfont\,$\pm$\,0.031}}} & \textcolor{resultGLM}{\mbox{0.652{\fontsize{6}{7}\selectfont\,$\pm$\,0.015}}} & \textcolor{resultDS}{\mbox{0.820{\fontsize{6}{7}\selectfont\,$\pm$\,0.035}}} \\
\midrule
\textbf{EDL (ours)} & \textcolor{resultKimi}{\textbf{98.5}} & \textcolor{resultGLM}{92.4} & \textcolor{resultDS}{98.5} & \textcolor{resultKimi}{\mbox{\textbf{72.73}{\fontsize{6}{7}\selectfont\,$\pm$\,3.71}}} & \textcolor{resultGLM}{\mbox{\textbf{62.12}{\fontsize{6}{7}\selectfont\,$\pm$\,4.29}}} & \textcolor{resultDS}{\mbox{\textbf{75.76}{\fontsize{6}{7}\selectfont\,$\pm$\,5.67}}} & \textcolor{resultKimi}{\mbox{\textbf{0.823}{\fontsize{6}{7}\selectfont\,$\pm$\,0.020}}} & \textcolor{resultGLM}{\mbox{\textbf{0.736}{\fontsize{6}{7}\selectfont\,$\pm$\,0.021}}} & \textcolor{resultDS}{\mbox{\textbf{0.862}{\fontsize{6}{7}\selectfont\,$\pm$\,0.019}}} \\
\bottomrule
\end{tabularx}
\end{table}

\begin{table}[!t]
\centering
\caption{NatureBench Lite results (avg@3). Each metric is computed over ten tasks per repetition and averaged across three search repetitions, with the SD below each mean. RankScore is the mean normalized task rank defined in Eq.~\eqref{eq:nature-rankscore}. M-SOTA and S-SOTA give the percentages of tasks with $g>0$ and $g>0.1$, respectively. Bold marks the highest mean per model and metric, including ties.}
\label{tab:nature}
\fontsize{8}{9}\selectfont
\setlength{\tabcolsep}{1.5pt}
\newcommand{\naturescore}[3]{\textcolor{#1}{\shortstack{#2\\[-1pt]{\fontsize{7}{8}\selectfont$\pm\,#3$}}}}
\begin{tabular*}{\linewidth}{@{\extracolsep{\fill}}l*{9}{c}@{}}
\toprule
Harness & \multicolumn{3}{c}{RankScore $\uparrow$} & \multicolumn{3}{c}{M-SOTA (\%) $\uparrow$} & \multicolumn{3}{c}{S-SOTA (\%) $\uparrow$} \\
\cmidrule(lr){2-4}\cmidrule(lr){5-7}\cmidrule(lr){8-10}
 & \textcolor{resultKimi}{Kimi} & \textcolor{resultGLM}{GLM} & \textcolor{resultDS}{DS} & \textcolor{resultKimi}{Kimi} & \textcolor{resultGLM}{GLM} & \textcolor{resultDS}{DS} & \textcolor{resultKimi}{Kimi} & \textcolor{resultGLM}{GLM} & \textcolor{resultDS}{DS} \\
\midrule
OpenMLE-Evo (meta signals) & \naturescore{resultKimi}{0.3578}{0.0597} & \naturescore{resultGLM}{0.3750}{0.0715} & \naturescore{resultDS}{0.5317}{0.0370} & \naturescore{resultKimi}{46.67}{4.71} & \naturescore{resultGLM}{53.33}{9.43} & \naturescore{resultDS}{83.33}{4.71} & \naturescore{resultKimi}{16.67}{4.71} & \naturescore{resultGLM}{26.67}{9.43} & \naturescore{resultDS}{56.67}{4.71} \\[2pt]
ML-Master 2.0 & \naturescore{resultKimi}{0.5611}{0.0299} & \naturescore{resultGLM}{0.6156}{0.0358} & \naturescore{resultDS}{0.4128}{0.1276} & \naturescore{resultKimi}{56.67}{9.43} & \naturescore{resultGLM}{80.00}{0.00} & \naturescore{resultDS}{70.00}{21.60} & \naturescore{resultKimi}{40.00}{8.16} & \naturescore{resultGLM}{33.33}{4.71} & \naturescore{resultDS}{53.33}{17.00} \\[2pt]
MLEvolve & \naturescore{resultKimi}{0.4689}{0.0093} & \naturescore{resultGLM}{0.3789}{0.0791} & \naturescore{resultDS}{0.5150}{0.0389} & \naturescore{resultKimi}{60.00}{8.16} & \naturescore{resultGLM}{56.67}{9.43} & \naturescore{resultDS}{83.33}{4.71} & \naturescore{resultKimi}{23.33}{20.55} & \naturescore{resultGLM}{23.33}{12.47} & \naturescore{resultDS}{\textbf{70.00}}{0.00} \\[2pt]
EvoX & \naturescore{resultKimi}{0.6367}{0.1034} & \naturescore{resultGLM}{0.5306}{0.0382} & \naturescore{resultDS}{0.5567}{0.0347} & \naturescore{resultKimi}{76.67}{4.71} & \naturescore{resultGLM}{73.33}{4.71} & \naturescore{resultDS}{\textbf{86.67}}{9.43} & \naturescore{resultKimi}{40.00}{8.16} & \naturescore{resultGLM}{30.00}{8.16} & \naturescore{resultDS}{53.33}{4.71} \\[2pt]
\midrule
\textbf{EDL (ours)} & \naturescore{resultKimi}{\textbf{0.7089}}{0.0457} & \naturescore{resultGLM}{\textbf{0.6500}}{0.0850} & \naturescore{resultDS}{\textbf{0.6172}}{0.0293} & \naturescore{resultKimi}{\textbf{80.00}}{14.14} & \naturescore{resultGLM}{\textbf{86.67}}{4.71} & \naturescore{resultDS}{\textbf{86.67}}{4.71} & \naturescore{resultKimi}{\textbf{50.00}}{21.60} & \naturescore{resultGLM}{\textbf{50.00}}{0.00} & \naturescore{resultDS}{63.33}{4.71} \\[2pt]
\bottomrule
\end{tabular*}
\end{table}

\paragraph{Harnesses and baselines.}
We use Kimi K2.6 \citep{moonshot2026kimik26}, GLM 5.2 \citep{glm2026glm5}, and DeepSeek-V4.1-Flash \citep{deepseek2026v41flash} as backbone models.
The original AIRA-Evo uses the current node score to drive source selection \citep{toledo2025aira}. Its variant using meta signals and OpenMLE-Evo both use three factors for source selection: current score, delta score, and novelty \citep{yang2026frontisma1}.
ML-Master 2.0, MLEvolve, and EvoX provide complete-harness alternatives based on experience reuse, pipeline-graph search, and strategy evolution \citep{zhu2026mlmaster,du2026mlevolve,liu2026evox}.
Appendix~\ref{app:frameworks} summarizes the distinctive designs of these frameworks; EDL implementation details appear in Appendix~\ref{app:implementation}.

\subsection{Main Experiment Results}
\label{sec:experiment-results}

\paragraph{Overall performance and cross-benchmark generalization.}
On MLE-Lite, \discovery\ achieves the highest Human Rank across all three backbones, improving by 0.019--0.037 over the strongest baselines (Table~\ref{tab:main}). It also achieves the highest or tied-highest medal rate, reaching 72.73\% with Kimi versus 66.67\% for the strongest baseline.
On NatureBench Lite, \discovery\ achieves the highest mean RankScore on all three backbones
(Table~\ref{tab:nature}). The margins over the best competing harness are 0.0722 with Kimi
(EvoX), 0.0344 with GLM (ML-Master 2.0), and 0.0605 with DeepSeek (EvoX).
With DeepSeek, \discovery\ and EvoX tie on M-SOTA at 86.67\%, while MLEvolve leads
on S-SOTA at 70.00\%, compared with 63.33\% for \discovery.
These comparisons cover both numerical node-expansion frameworks that use meta signals and frameworks in which LLMs influence selected search decisions. Across both benchmarks, these results favor \discovery's design of organizing meta signals and inspecting their supporting evidence to jointly choose operations, sources, and modification plans over both alternatives.\par

\begin{figure}[!htb]
\centering
\includegraphics[width=0.85\linewidth]{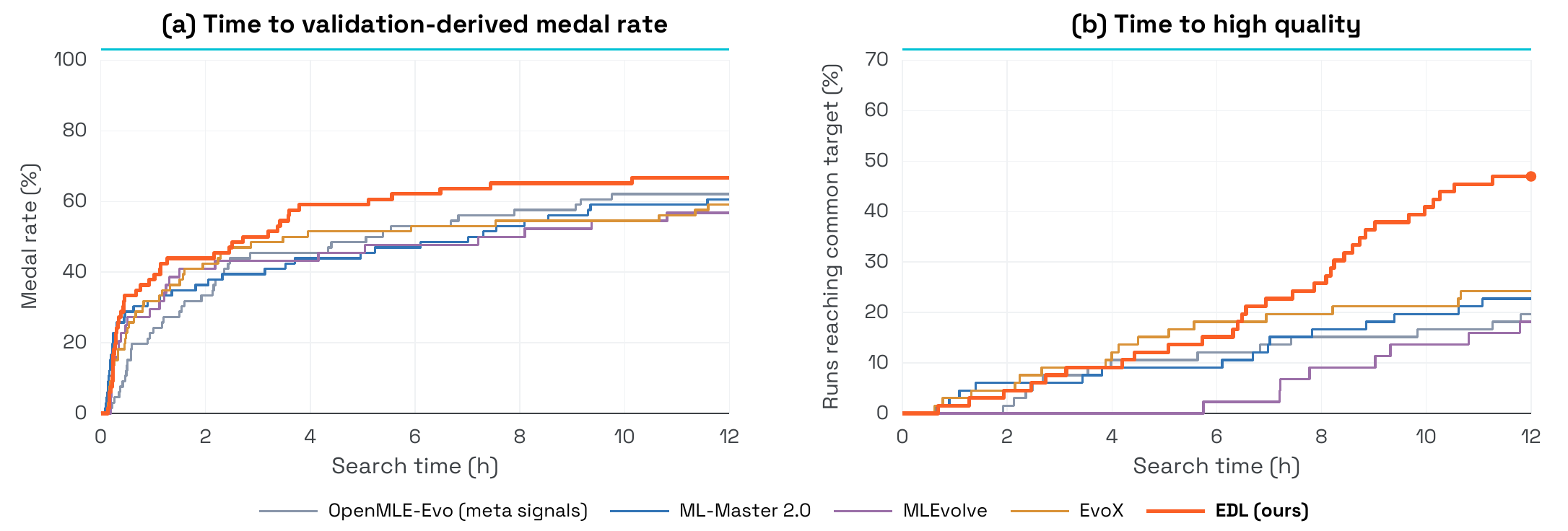}
\caption{Search efficiency of OpenMLE-Evo (meta signals), ML-Master 2.0, MLEvolve, EvoX, and EDL with Kimi K2.6 on 22 MLE-Lite tasks. \textbf{(a)} Medal rate derived from the best validation score available in each run over time. \textbf{(b)} Fraction of runs reaching a shared high-quality target for each task, defined as the 75th percentile of the best validation scores from six reference runs.}
\label{fig:kimi-efficiency}
\end{figure}

\paragraph{Search efficiency and target attainment.}
Counting both planning and execution in elapsed wall-clock time,
\discovery's validation-derived medal rate at two hours exceeds EvoX,
the strongest competitor, by 1.52 percentage points and OpenMLE-Evo by
10.61 points (Figure~\ref{fig:kimi-efficiency}a). These early gains indicate
faster convergence toward medal-level solutions. By six hours, \discovery\
reaches 62.12\%, matching the highest baseline rate at twelve hours
(OpenMLE-Evo), and continues to 66.67\% at twelve hours.
To assess continued progress toward better solutions,
Figure~\ref{fig:kimi-efficiency}b reports the fraction of runs reaching a
shared high-quality target: the task's 75th percentile of reference-run best
validation scores (Appendix~\ref{app:kimi-efficiency}). Although early
attainment is mixed, \discovery's lead over EvoX grows from 6.06 percentage
points at eight hours to 22.73 points at twelve hours as search continues.
The Leaf Classification case in Appendix~\ref{app:kimi-efficiency}
(Figure~\ref{fig:kimi-leaf-case}) illustrates how accumulated evidence guided
one late-stage search. After a trial with test-time augmentation increased
validation log loss, OEC returned to the stronger calibrated parent.
Subsequent weight-averaging trials reduced log loss from 0.00993 to 0.00212
by 11.19 hours.
With Kimi K2.6, EDL uses 1.49M tokens per task-run versus OpenMLE-Evo's 0.69M
(inference costs in Appendix~\ref{app:inference-cost}).

\begin{figure}[!htb]
\centering
\includegraphics[width=0.85\linewidth]{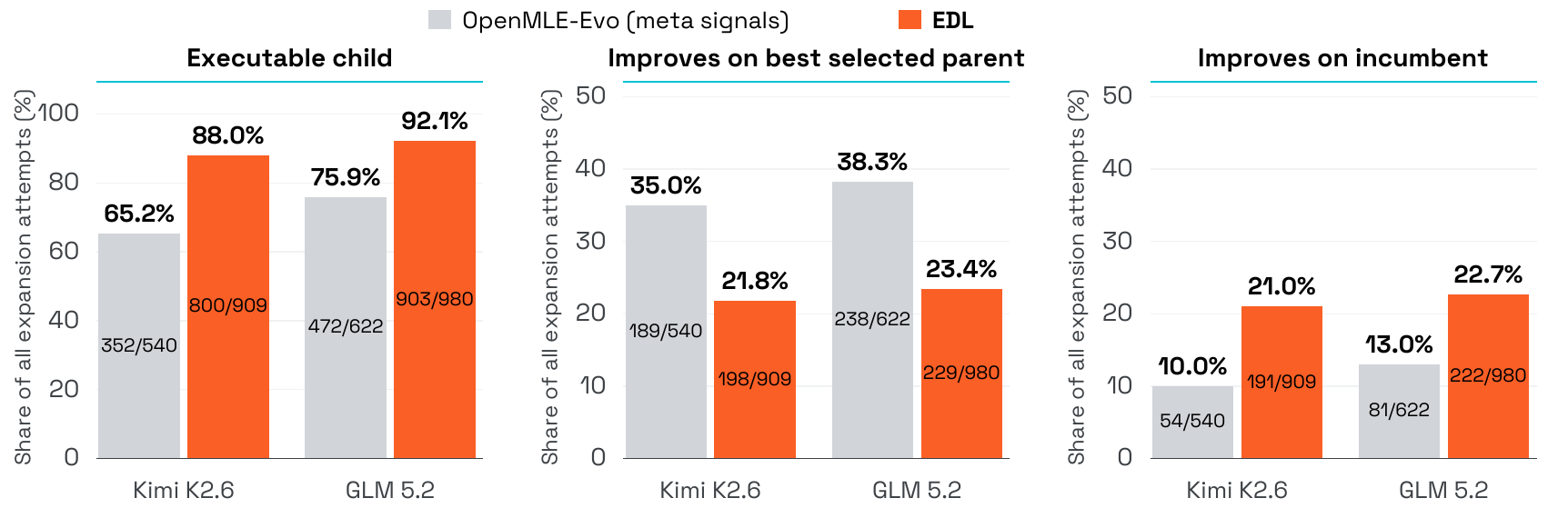}
\caption{Improve/Crossover outcomes for OpenMLE-Evo (meta signals) and EDL with Kimi K2.6 and GLM 5.2. The panels show the fractions of attempts that produce an executable child (left), improve on the best selected parent (middle), or improve on the \emph{incumbent}, the best solution found in that run before the action (right). Labels inside the bars give outcome counts over all attempts, including failures.}
\label{fig:action-yield}
\end{figure}

\paragraph{Useful progress per attempted experiment.}
Figure~\ref{fig:action-yield} compares OEC's joint choice of operation and sources with OpenMLE-Evo's numerical source selection (Appendix~\ref{app:action-yield}). A larger fraction of \discovery\ attempts produce an executable child. A smaller fraction improve on the best selected parent, yet a larger fraction improve on the incumbent.

Most \discovery\ children that beat the best selected parent also beat the incumbent. OEC compares candidate experiments across directions and more often selects the incumbent as a source. When it does, the two comparisons coincide. Many OpenMLE-Evo children improve on the best selected parent while remaining below the incumbent. Appendix~\ref{app:jigsaw-case} traces how inspected histories and code inform an executed combination plan.

\subsection{Ablation Study}
\label{sec:ablations}
We compare OEC variants on 22 MLE-Lite tasks with DeepSeek-V4.1-Flash
(Table~\ref{tab:ablation}). \textbf{No groups} lists each candidate separately
in the search overview. \textbf{Fixed route} uses a numerical rule to assign
operations and sources. \textbf{Fixed evidence} supplies quality-ranked code
and recent histories at the start of each planning round. This also limits
which candidates OEC can reuse, since it must read a source's full code
before selecting it. Appendix~\ref{app:ablations} describes the interventions.

\begin{figure}[!htb]
\centering
\includegraphics[width=\linewidth]{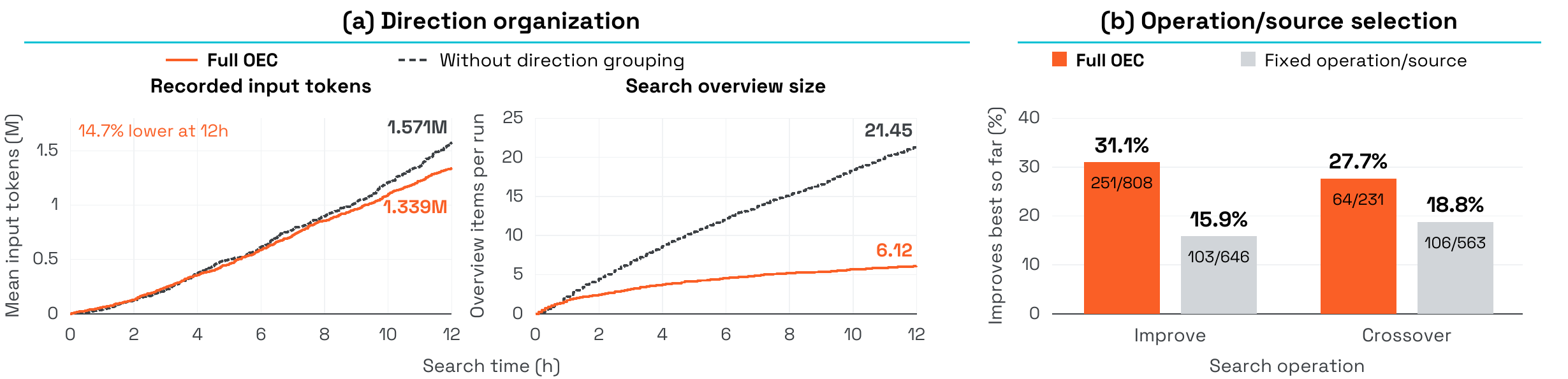}
\caption{OEC ablation results. (a) Mean cumulative input tokens and search overview size during the first 12 wall-clock hours. Overview items are direction groups for OEC and individual candidates without grouping. (b) Fraction of actions that improve the best validation score found so far over complete searches, including failures; labels show improvements/attempts.}
\label{fig:ablation-diagnostics}
\end{figure}

\paragraph{Direction grouping and action selection.}
After 12 wall-clock hours, grouping candidates by direction reduces the
number of overview entries by 71.5\% and cumulative input tokens by 14.7\%
relative to No groups (Figure~\ref{fig:ablation-diagnostics}a).
Over complete searches, Full OEC improves the best validation score
50.7\% more often in total than Fixed route, with 14.1\% fewer attempts.
Both Improve and Crossover beat the previous best on a larger fraction
of attempts (Figure~\ref{fig:ablation-diagnostics}b).

\paragraph{History retrieval with matched source eligibility.}
Does choosing which histories to read help when the same rule governs
which code OEC can reuse? In each round, both variants rank the candidates
in their own search state by quality, preload the eligible sources' code,
and allow no further code retrieval. Under the same action constraints
and history-query limits, selecting histories on demand raises mean medal
rate from 69.70\% to 74.24\% and mean Human Rank from 0.841 to 0.854
(Table~\ref{tab:ablation}).

In 19 of 313 adaptive planning sessions
linked to execution, OEC read histories from directions outside the
eligible set. Those directions could inform the plan even when their
code was ineligible for reuse.

Full OEC also selects which code to inspect. On the same recorded decision
states, it reads fewer complete exemplars per round than fixed retrieval
(1.96 versus 3.44) and accesses code or histories outside the fixed bundle in
20.2\% of rounds. Across task-runs, Full OEC earns a 75.76\% medal rate
versus 68.18\% for Fixed evidence and uses 33.5\% more tokens.
Appendix~\ref{app:adaptive-evidence-traces} traces one such code transfer.
Appendix~\ref{app:supplementary-ablations} (Table~\ref{tab:supplementary-ablations})
reports results for restricted routing, semantic admission checks,
batch size, and repeat count.

\begin{table}[!htbp]
\centering
\small
\caption{OEC ablations on MLE-Lite. \emph{Full OEC} groups candidates by direction, inspects evidence on demand, and jointly selects operations and sources. \emph{No groups} lists candidates individually. \emph{Fixed route} assigns operations and sources by a numerical rule. \emph{Fixed evidence} supplies only quality-ranked code and recent histories. With the same source eligibility rule, \emph{Static histories} supplies records in advance and \emph{Adaptive histories} lets OEC choose which records to read. Values are means $\pm$ SD over three repetitions of 22 tasks. Higher is better for both metrics.}
\label{tab:ablation}

\setlength{\tabcolsep}{3pt}
\renewcommand{\arraystretch}{1.12}
\begin{tabular*}{\linewidth}{@{}l@{\extracolsep{\fill}}cc@{}}
\toprule
Variant & Medal rate (\%) & Human Rank \\
\midrule
Full OEC & $\mathbf{75.76}\pm5.67$ & $\mathbf{0.862}\pm0.019$ \\
No groups & $69.70\pm2.14$ & $0.837\pm0.008$ \\
Fixed route & $69.70\pm2.14$ & $0.833\pm0.022$ \\
Fixed evidence & $68.18\pm6.43$ & $0.832\pm0.013$ \\
\midrule
\multicolumn{3}{@{}l}{\emph{History retrieval with matched source eligibility}} \\
Static histories & $69.70\pm2.14$ & $0.841\pm0.003$ \\
Adaptive histories & $\mathbf{74.24}\pm2.14$ & $\mathbf{0.854}\pm0.018$ \\
\bottomrule
\end{tabular*}
\end{table}

\subsection{Task Generalization and Coding-Agent Harness Integration}
\label{sec:oec-extension}

\paragraph{Generalization to nanoGPT optimizer development.}
We apply EDL to the nanoGPT speedrun \citep{prime2026nanogpt}, retaining its
evidence-guided selection of operations and sources and adapting execution
and evaluation to optimizer development. The objective is to minimize the
number of training steps required to reach a mean validation loss below
3.27859 across eight seeds. Local runs use eight L20X GPUs (140\,GB each).
Figure~\ref{fig:nanogpt-oec-extension} compares the trajectories over a
common 24-hour wall-clock window. With both backbones, EDL finds lower-step
solutions within this window than single-session Claude Code (CC).

\begin{figure}[H]
\centering
\includegraphics[width=\linewidth]{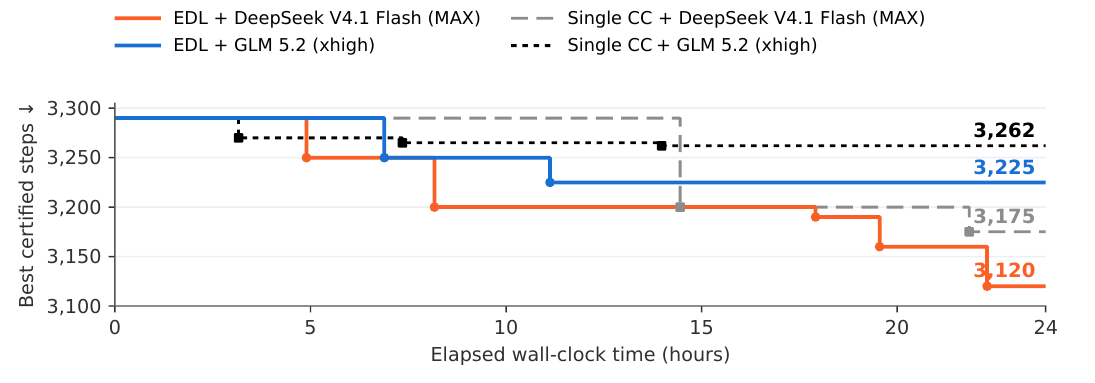}
\caption{NanoGPT search progress. Curves carry forward the best certified step count
(lower is better). We cap the comparison at 24 wall-clock hours because the official
GLM 5.2 Claude Code run spans 23.8 hours. Figure~\ref{fig:discovery_roadmap_abc_kimi_oec_gap_frontis}c
shows our local DeepSeek runs through 33.7 hours of net research time.}
\label{fig:nanogpt-oec-extension}
\end{figure}

\paragraph{Integrating EDL with a coding-agent harness.}
Algorithms can span multiple files and upstream libraries, with dependencies
that emerge during code inspection or debugging. Within each experiment
node, EDL uses a persistent coding-agent session to inspect evidence, plan
experiments, implement and debug changes, and review results. Across nodes, EDL organizes outcomes into reports and
meta signals that OEC uses to jointly select an operation, source
candidates, and a modification plan. In the original MLE implementation,
OEC can inspect trial records for other variants in a direction, but full-code
retrieval is limited to the current best valid exemplar. On AI4AI-Bench,
Claude Code lets OEC search archived trials and read source files from
lower-scoring variants directly (Appendix~\ref{app:oec-limits}).

We compare EDL integrated with Claude Code against single-session CC on
eight AI4AI-Bench tasks \citep{ai4ai2026bench}. We omit OpenR1 code SFT
and RAGEN Sokoban GRPO because their reported peak memory use on B300
GPUs exceeds our 140\,GB GPU capacity. Both agents have a nominal four-hour
exploration budget per task and inspect and modify workspaces with multiple
source files and interdependent components. Single-session CC follows the
benchmark setup. EDL searches across experiment nodes with a fixed
execution-time allocation per node to make their outcomes comparable.
The selected solution then enters the Formal execution phase for up to
12 hours. EDL outperforms single-session CC on seven of eight tasks
(Table~\ref{tab:ai4ai-cc-extension}).

With DeepSeek-V4.1-Flash on one L20X, EDL surpasses the best published
single-B300 results on two tasks (Figure~\ref{fig:discovery_roadmap_abc_kimi_oec_gap_frontis}c).
Its DDPO aesthetic score is 18.71 versus 17.668 for Claude Opus~5 (max),
and its DiGress test NLL is 42.26 versus 63.72 for GPT-5.6 Sol (xhigh).

\begin{table}[!htb]
\centering
\caption{Local AI4AI-Bench Formal scores. Both methods use DeepSeek-V4.1-Flash, one L20X GPU (140\,GB) per task, and the same per-task exploration and Formal execution budgets. Bold indicates the better score for each task.}
\label{tab:ai4ai-cc-extension}
\small
\setlength{\tabcolsep}{5pt}
\renewcommand{\arraystretch}{1.08}
\begin{tabularx}{\linewidth}{@{}lYrr@{}}
\toprule
Task & Metric & Single CC & EDL \\
\midrule
DDPO & Aesthetic score $\uparrow$ & 9.33 & \textbf{18.71} \\
DiGress & NLL $\downarrow$ & 65.02 & \textbf{42.26} \\
DPO & IFEval accuracy $\uparrow$ & 0.4818 & \textbf{0.5133} \\
Model Soup & Top-1 accuracy $\uparrow$ & 0.6970 & \textbf{0.6986} \\
NPO & Unlearning score $\uparrow$ & 0.9491 & \textbf{0.9994} \\
OWL & Perplexity $\downarrow$ & 18.52 & \textbf{17.67} \\
RM & RewardBench score $\uparrow$ & 64.66 & \textbf{72.39} \\
OPD & Math accuracy $\uparrow$ & \textbf{0.4260} & 0.4182 \\
\bottomrule
\end{tabularx}
\end{table}

\paragraph{Reusing an operation from the lowest-scoring DDPO trial.}
EDL's strongest DDPO training recipe borrowed a step from trial $n_3$, which
scored 4.32 on the 64-image aesthetic evaluation
(Figure~\ref{fig:ddpo-search}). Its log showed that it could cheaply add
noise to a generated image and reconstruct it in one step. OEC proposed
combining that operation with $n_5$'s method for backpropagating the
aesthetic reward. The resulting trial, $n_7$, used each batch for four
reward-gradient updates and scored 9.47.

OEC then varied the number of updates per batch. The score rose to 9.68
with eight updates ($n_8$) and reached 10.40 with 16 ($n_9$) after
3.37 hours, compared with a best of 6.57 for single-session CC on the same
evaluation seed. With 32 updates ($n_{10}$), the run completed more
optimizer steps but sampled fewer fresh images, and the score fell to 9.00.
EDL therefore retrained the 16-update recipe. On the final 256-image
evaluation, it achieved a mean aesthetic score of 18.71, compared with
9.33 for single-session CC (Table~\ref{tab:ai4ai-cc-extension}).

\begin{figure}[!htb]
\centering
\includegraphics[width=\linewidth]{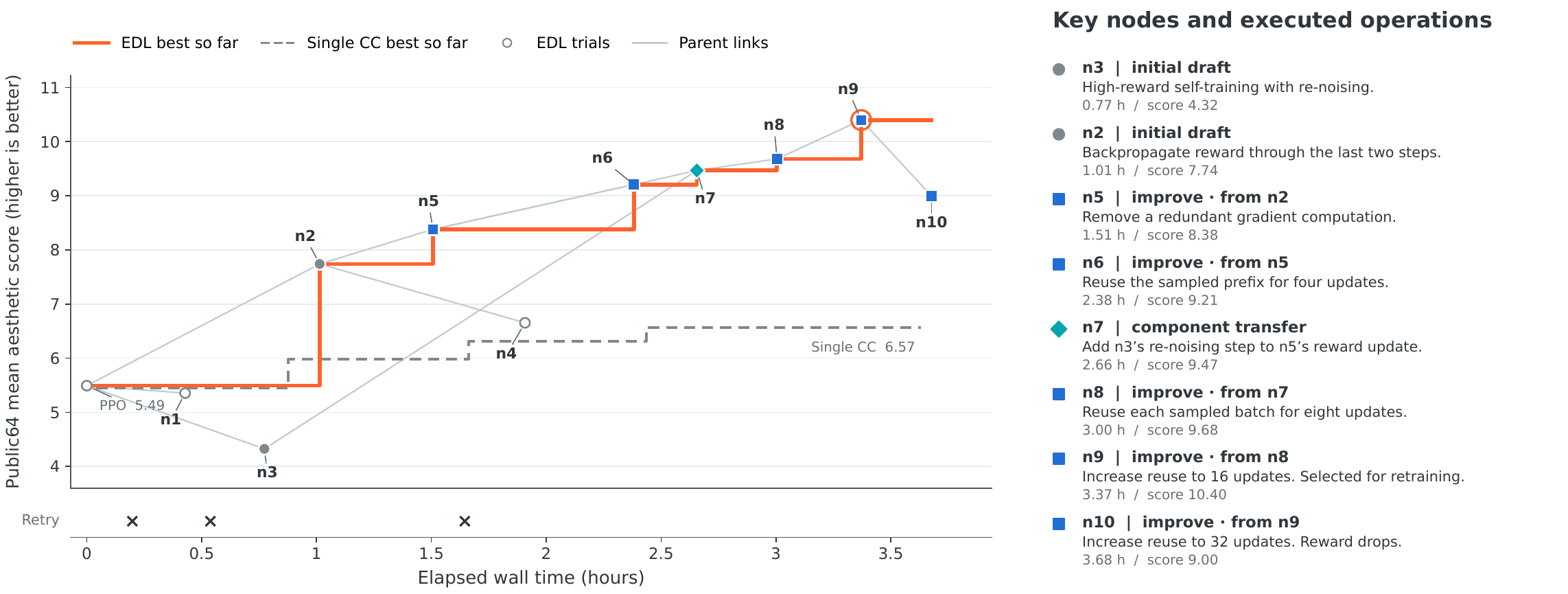}
\caption{DDPO search on AI4AI-Bench. The left panel tracks the best
64-image aesthetic score over time for EDL and single-session Claude Code.
Points mark individual EDL trials, and gray lines connect them to their
parents. The right panel summarizes the training changes and scores for
key trials.}
\label{fig:ddpo-search}
\end{figure}

% Keep Table 4 and Figure 7 above the conclusion on the final text page.
\newpage
\section{Conclusion}
\discovery\ connects accumulated trial evidence to experimental decisions. Its outer loop organizes successful and failed trials, while \method\ inspects the evidence to jointly select operations, sources, and modification plans. Experiments across backbones and task settings support gains in solution quality and search efficiency, with further evidence from EDL-guided Claude Code. Component interventions support the roles of evidence organization, action selection, and adaptive retrieval. These gains incur additional inference costs. Appendix~\ref{sec:discussion} examines the task-specific rules needed to adapt EDL and the limits of comparing search methods under different budgets. Future work will train OEC on search trajectories to prioritize informative queries and productive experiments, jointly optimizing solution quality and decision cost. Distillation into smaller controllers offers a further path toward efficient evidence-driven search.

\clearpage
\endgroup
\bibliography{references}

\begin{thebibliography}{35}
\providecommand{\natexlab}[1]{#1}
\providecommand{\url}[1]{\texttt{#1}}
\expandafter\ifx\csname urlstyle\endcsname\relax
  \providecommand{\doi}[1]{doi: #1}\else
  \providecommand{\doi}{doi: \begingroup \urlstyle{rm}\Url}\fi

\bibitem[Agrawal et~al.(2026)Agrawal, Tan, Soylu, Ziems, Khare, Opsahl-Ong, Singhvi, Shandilya, Ryan, Jiang, Potts, Sen, Dimakis, Stoica, Klein, Zaharia, and Khattab]{agrawal2025gepa}
Lakshya~A. Agrawal, Shangyin Tan, Dilara Soylu, Noah Ziems, Rishi Khare, Krista Opsahl-Ong, Arnav Singhvi, Herumb Shandilya, Michael~J. Ryan, Meng Jiang, Christopher Potts, Koushik Sen, Alex Dimakis, Ion Stoica, Dan Klein, Matei Zaharia, and Omar Khattab.
\newblock {GEPA: Reflective Prompt Evolution Can Outperform Reinforcement Learning}.
\newblock In \emph{International Conference on Learning Representations}, 2026.
\newblock URL \url{https://proceedings.iclr.cc/paper_files/paper/2026/hash/0e9e708b6f48e14fd0ac29e167413f76-Abstract-Conference.html}.

\bibitem[Chan et~al.(2025)Chan, Chowdhury, Jaffe, Aung, Sherburn, Mays, Starace, Liu, Maksin, Patwardhan, Madry, and Weng]{chan2024mle}
Jun~Shern Chan, Neil Chowdhury, Oliver Jaffe, James Aung, Dane Sherburn, Evan Mays, Giulio Starace, Kevin Liu, Leon Maksin, Tejal Patwardhan, Aleksander Madry, and Lilian Weng.
\newblock {MLE-bench: Evaluating Machine Learning Agents on Machine Learning Engineering}.
\newblock In \emph{International Conference on Learning Representations}, 2025.
\newblock URL \url{https://proceedings.iclr.cc/paper_files/paper/2025/hash/7e3767db483c942b883eb4f8cfb74e31-Abstract-Conference.html}.

\bibitem[Chen et~al.(2026)Chen, Mishra, Nam, Meng, Pfister, and Yoon]{chen2026mars}
Jiefeng Chen, Bhavana~Dalvi Mishra, Jaehyun Nam, Rui Meng, Tomas Pfister, and Jinsung Yoon.
\newblock {MARS: Modular Agent with Reflective Search for Automated AI Research}.
\newblock In \emph{International Conference on Machine Learning}, 2026.
\newblock URL \url{https://arxiv.org/abs/2602.02660}.

\bibitem[Chi et~al.(2024)Chi, Lin, Hong, Pan, Fei, Mei, Liu, Pang, Kwok, Zhang, Liu, and Wu]{chi2024sela}
Yizhou Chi, Yizhang Lin, Sirui Hong, Duyi Pan, Yaying Fei, Guanghao Mei, Bangbang Liu, Tianqi Pang, Jacky Kwok, Ceyao Zhang, Bang Liu, and Chenglin Wu.
\newblock {SELA: Tree-Search Enhanced LLM Agents for Automated Machine Learning}.
\newblock \emph{arXiv preprint arXiv:2410.17238}, 2024.
\newblock URL \url{https://arxiv.org/abs/2410.17238}.

\bibitem[{DeepSeek-AI} et~al.(2026)]{deepseek2026v41flash}
{DeepSeek-AI} et~al.
\newblock {DeepSeek-V4.1-Flash: Pushing the Limits of KV Cache Compression}.
\newblock \emph{arXiv preprint arXiv:2609.19969}, 2026.
\newblock URL \url{https://arxiv.org/abs/2609.19969}.

\bibitem[Du et~al.(2026)Du, Yan, Shi, Cao, Feng, et~al.]{du2026mlevolve}
Shangheng Du, Xiangchao Yan, Jinxin Shi, Zongsheng Cao, Shiyang Feng, et~al.
\newblock {MLEvolve: A Self-Evolving Framework for Automated Machine Learning Algorithm Discovery}.
\newblock \emph{arXiv preprint arXiv:2606.06473}, 2026.
\newblock URL \url{https://arxiv.org/abs/2606.06473}.

\bibitem[Feurer et~al.(2015)Feurer, Klein, Eggensperger, Springenberg, Blum, and Hutter]{feurer2015autosklearn}
Matthias Feurer, Aaron Klein, Katharina Eggensperger, Jost Springenberg, Manuel Blum, and Frank Hutter.
\newblock {Efficient and Robust Automated Machine Learning}.
\newblock In \emph{Advances in Neural Information Processing Systems}, volume~28, 2015.
\newblock URL \url{https://proceedings.neurips.cc/paper/2015/hash/11d0e6287202fced83f79975ec59a3a6-Abstract.html}.

\bibitem[Fialho et~al.(2010)Fialho, Da~Costa, Schoenauer, and Sebag]{fialho2010aos}
{\'A}lvaro Fialho, Luis Da~Costa, Marc Schoenauer, and Mich{\`e}le Sebag.
\newblock {Analyzing Bandit-based Adaptive Operator Selection Mechanisms}.
\newblock \emph{Annals of Mathematics and Artificial Intelligence}, 60:\penalty0 25--64, 2010.
\newblock \doi{10.1007/s10472-010-9213-y}.
\newblock URL \url{https://doi.org/10.1007/s10472-010-9213-y}.

\bibitem[Foster et~al.(2026)Foster, Al~Omari, Fu, Mann, Domond, et~al.]{foster2026rpm}
Thomas~Simon Foster, Bassel Al~Omari, Tingchen Fu, Thomas Mann, Carl Domond, et~al.
\newblock {AI Research Preference Models}.
\newblock \emph{arXiv preprint arXiv:2608.13940}, 2026.
\newblock URL \url{https://arxiv.org/abs/2608.13940}.

\bibitem[{GLM-5-Team} et~al.(2026)]{glm2026glm5}
{GLM-5-Team} et~al.
\newblock {GLM-5: from Vibe Coding to Agentic Engineering}.
\newblock \emph{arXiv preprint arXiv:2602.15763}, 2026.
\newblock URL \url{https://arxiv.org/abs/2602.15763}.

\bibitem[Guo et~al.(2024)Guo, Deng, Wen, Chen, Chang, and Wang]{guo2024dsagent}
Siyuan Guo, Cheng Deng, Ying Wen, Hechang Chen, Yi~Chang, and Jun Wang.
\newblock {DS-Agent: Automated Data Science by Empowering Large Language Models with Case-Based Reasoning}.
\newblock In \emph{Proceedings of the 41st International Conference on Machine Learning}, volume 235, pages 16813--16848, 2024.
\newblock URL \url{https://proceedings.mlr.press/v235/guo24b.html}.

\bibitem[Huang et~al.(2024)Huang, Vora, Liang, and Leskovec]{huang2024mlagentbench}
Qian Huang, Jian Vora, Percy Liang, and Jure Leskovec.
\newblock {MLAgentBench: Evaluating Language Agents on Machine Learning Experimentation}.
\newblock In \emph{Proceedings of the 41st International Conference on Machine Learning}, volume 235, pages 20271--20309, 2024.
\newblock URL \url{https://proceedings.mlr.press/v235/huang24y.html}.

\bibitem[Jiang et~al.(2025)Jiang, Schmidt, Srikanth, Xu, Kaplan, Jacenko, and Wu]{jiang2025aide}
Zhengyao Jiang, Dominik Schmidt, Dhruv Srikanth, Dixing Xu, Ian Kaplan, Deniss Jacenko, and Yuxiang Wu.
\newblock {AIDE: AI-Driven Exploration in the Space of Code}.
\newblock \emph{arXiv preprint arXiv:2502.13138}, 2025.
\newblock URL \url{https://arxiv.org/abs/2502.13138}.

\bibitem[Katona et~al.(2021)Katona, Franks, and Walker]{katona2021evolvability}
Adam Katona, Daniel~W. Franks, and James~Alfred Walker.
\newblock {Quality Evolvability ES: Evolving Individuals With a Distribution of Well Performing and Diverse Offspring}.
\newblock In \emph{ALIFE 2021: The 2021 Conference on Artificial Life}. MIT Press, 2021.
\newblock \doi{10.1162/isal_a_00414}.
\newblock URL \url{https://eprints.whiterose.ac.uk/id/eprint/174461/}.

\bibitem[Lange et~al.(2025)Lange, Imajuku, and Cetin]{lange2025shinka}
Robert~Tjarko Lange, Yuki Imajuku, and Edoardo Cetin.
\newblock {ShinkaEvolve: Towards Open-Ended and Sample-Efficient Program Evolution}.
\newblock \emph{arXiv preprint arXiv:2509.19349}, 2025.
\newblock URL \url{https://arxiv.org/abs/2509.19349}.

\bibitem[Lehman et~al.(2024)Lehman, Gordon, Jain, Ndousse, Yeh, and Stanley]{lehman2022elm}
Joel Lehman, Jonathan Gordon, Shawn Jain, Kamal Ndousse, Cathy Yeh, and Kenneth~O. Stanley.
\newblock {Evolution Through Large Models}.
\newblock In Wolfgang Banzhaf, Penousal Machado, and Mengjie Zhang, editors, \emph{Handbook of Evolutionary Machine Learning}, pages 331--366. Springer, 2024.
\newblock \doi{10.1007/978-981-99-3814-8_11}.
\newblock URL \url{https://link.springer.com/chapter/10.1007/978-981-99-3814-8_11}.

\bibitem[Liu et~al.(2026)Liu, Agarwal, Maheswaran, Cemri, Li, et~al.]{liu2026evox}
Shu Liu, Shubham Agarwal, Monishwaran Maheswaran, Mert Cemri, Zhifei Li, et~al.
\newblock {EvoX: Meta-Evolution for Automated Discovery}.
\newblock \emph{arXiv preprint arXiv:2602.23413}, 2026.
\newblock URL \url{https://arxiv.org/abs/2602.23413}.

\bibitem[Lu et~al.(2024)Lu, Lu, Lange, Foerster, Clune, and Ha]{lu2024scientist}
Chris Lu, Cong Lu, Robert~Tjarko Lange, Jakob Foerster, Jeff Clune, and David Ha.
\newblock {The AI Scientist: Towards Fully Automated Open-Ended Scientific Discovery}.
\newblock \emph{arXiv preprint arXiv:2408.06292}, 2024.
\newblock URL \url{https://arxiv.org/abs/2408.06292}.

\bibitem[{Moonshot AI}(2026)]{moonshot2026kimik26}
{Moonshot AI}.
\newblock {Kimi K2.6 Model Card}.
\newblock Hugging Face, 2026.
\newblock URL \url{https://huggingface.co/moonshotai/Kimi-K2.6}.

\bibitem[Mouret and Clune(2015)]{mouret2015map}
Jean-Baptiste Mouret and Jeff Clune.
\newblock {Illuminating Search Spaces by Mapping Elites}.
\newblock \emph{arXiv preprint arXiv:1504.04909}, 2015.
\newblock URL \url{https://arxiv.org/abs/1504.04909}.

\bibitem[{Navers Lab and Einsia.AI}(2026)]{ai4ai2026bench}
{Navers Lab and Einsia.AI}.
\newblock {AI4AI-Bench}: {AI} agent algorithm design benchmark.
\newblock \url{https://lab.einsia.ai/ai4ai/}, 2026.
\newblock Accessed October 30, 2026.

\bibitem[Novikov et~al.(2025)]{novikov2025alpha}
Alexander Novikov et~al.
\newblock {AlphaEvolve: A Coding Agent for Scientific and Algorithmic Discovery}.
\newblock \emph{arXiv preprint arXiv:2506.13131}, 2025.
\newblock URL \url{https://arxiv.org/abs/2506.13131}.

\bibitem[{Prime Intellect}(2026)]{prime2026nanogpt}
{Prime Intellect}.
\newblock {NanoGPT Speedrun Frontier}.
\newblock \url{https://www.primeintellect.ai/research/nanogpt-speedrun}, 2026.
\newblock Public trajectories accessed October 30, 2026.

\bibitem[Romera-Paredes et~al.(2024)Romera-Paredes, Barekatain, Novikov, et~al.]{romeraparedes2024funsearch}
Bernardino Romera-Paredes, Mohammadamin Barekatain, Alexander Novikov, et~al.
\newblock {Mathematical Discoveries from Program Search with Large Language Models}.
\newblock \emph{Nature}, 625:\penalty0 468--475, 2024.
\newblock \doi{10.1038/s41586-023-06924-6}.
\newblock URL \url{https://www.nature.com/articles/s41586-023-06924-6}.

\bibitem[Shinn et~al.(2023)Shinn, Cassano, Gopinath, Narasimhan, and Yao]{shinn2023reflexion}
Noah Shinn, Federico Cassano, Ashwin Gopinath, Karthik Narasimhan, and Shunyu Yao.
\newblock {Reflexion: Language Agents with Verbal Reinforcement Learning}.
\newblock In \emph{Advances in Neural Information Processing Systems}, volume~36, 2023.
\newblock URL \url{https://proceedings.neurips.cc/paper_files/paper/2023/hash/1b44b878bb782e6954cd888628510e90-Abstract-Conference.html}.

\bibitem[Thornton et~al.(2013)Thornton, Hutter, Hoos, and Leyton-Brown]{thornton2013autoweka}
Chris Thornton, Frank Hutter, Holger~H. Hoos, and Kevin Leyton-Brown.
\newblock {Auto-WEKA: Combined Selection and Hyperparameter Optimization of Classification Algorithms}.
\newblock In \emph{Proceedings of the 19th ACM SIGKDD International Conference on Knowledge Discovery and Data Mining}, pages 847--855, 2013.
\newblock \doi{10.1145/2487575.2487629}.
\newblock URL \url{https://doi.org/10.1145/2487575.2487629}.

\bibitem[Toledo et~al.(2025)Toledo, Hambardzumyan, Josifoski, Hazra, Baldwin, et~al.]{toledo2025aira}
Edan Toledo, Karen Hambardzumyan, Martin Josifoski, Rishi Hazra, Nicolas Baldwin, et~al.
\newblock {AI Research Agents for Machine Learning: Search, Exploration, and Generalization in MLE-bench}.
\newblock \emph{arXiv preprint arXiv:2507.02554}, 2025.
\newblock URL \url{https://arxiv.org/abs/2507.02554}.

\bibitem[Wan et~al.(2025)Wan, Dai, Wang, Li, Wang, Mao, Lan, and Xiao]{wan2025loongflow}
Chunhui Wan, Xunan Dai, Zhuo Wang, Minglei Li, Yanpeng Wang, Yinan Mao, Yu~Lan, and Zhiwen Xiao.
\newblock {LoongFlow: Directed Evolutionary Search via a Cognitive Plan-Execute-Summarize Paradigm}.
\newblock \emph{arXiv preprint arXiv:2512.24077}, 2025.
\newblock URL \url{https://arxiv.org/abs/2512.24077}.

\bibitem[Wang et~al.(2026)Wang, Cheng, Zuo, Zeng, He, Jiang, Yang, Wang, Zhao, Huang, Tian, Yuan, Zhong, Wang, Ding, Zhou, and Zhang]{wang2026naturebench}
Yuru Wang, Lejun Cheng, Yuxin Zuo, Sihang Zeng, Bingxiang He, Che Jiang, Junlin Yang, Yuchong Wang, Kaikai Zhao, Weifeng Huang, Kai Tian, Zhenzhao Yuan, Jincheng Zhong, Weizhi Wang, Ning Ding, Bowen Zhou, and Kaiyan Zhang.
\newblock {NatureBench: Can Coding Agents Match the Published SOTA of Nature-Family Papers?}
\newblock \emph{arXiv preprint arXiv:2606.24530}, 2026.
\newblock URL \url{https://arxiv.org/abs/2606.24530}.

\bibitem[Yamada et~al.(2025)Yamada, Lange, Lu, Hu, Lu, Foerster, Clune, and Ha]{yamada2025scientist}
Yutaro Yamada, Robert~Tjarko Lange, Cong Lu, Shengran Hu, Chris Lu, Jakob Foerster, Jeff Clune, and David Ha.
\newblock {The AI Scientist-v2: Workshop-Level Automated Scientific Discovery via Agentic Tree Search}.
\newblock \emph{arXiv preprint arXiv:2504.08066}, 2025.
\newblock URL \url{https://arxiv.org/abs/2504.08066}.

\bibitem[Yang et~al.(2026)Yang, Jiang, Fu, Luo, Ren, Wang, Zhao, Liu, Zuo, Wang, Fan, Tian, Yuan, Lin, Sheng, Qiang, Jia, Lv, Hua, Lei, Sun, Ding, Zhou, and Zhang]{yang2026frontisma1}
Junlin Yang, Che Jiang, Yu~Fu, Tianwei Luo, Can Ren, Weizhi Wang, Kaikai Zhao, Hongyi Liu, Yuxin Zuo, Yuru Wang, Yuchen Fan, Kai Tian, Zhenzhao Yuan, Xiaojian Lin, Li~Sheng, Rushi Qiang, Guoli Jia, Xingtai Lv, Ermo Hua, Dianqiao Lei, Youbang Sun, Ning Ding, Bowen Zhou, and Kaiyan Zhang.
\newblock {Frontis-MA1: Training an AI4AI Model towards Recursive Self-Improvement in Machine Learning Engineering}.
\newblock \emph{arXiv preprint arXiv:2607.28568}, 2026.
\newblock URL \url{https://arxiv.org/abs/2607.28568}.

\bibitem[Ye et~al.(2024)Ye, Wang, Cao, Berto, Hua, Kim, Park, and Song]{ye2024reevo}
Haoran Ye, Jiarui Wang, Zhiguang Cao, Federico Berto, Chuanbo Hua, Haeyeon Kim, Jinkyoo Park, and Guojie Song.
\newblock {ReEvo: Large Language Models as Hyper-Heuristics with Reflective Evolution}.
\newblock In \emph{Advances in Neural Information Processing Systems}, volume~37, 2024.
\newblock URL \url{https://proceedings.neurips.cc/paper_files/paper/2024/hash/4ced59d480e07d290b6f29fc8798f195-Abstract-Conference.html}.

\bibitem[Zhang et~al.(2026)Zhang, Yang, Yang, Xian, Li, Fang, Li, Wang, Xu, Zhang, Liu, and Bian]{zhang2026gome}
Yifei Zhang, Xu~Yang, Xiao Yang, Bowen Xian, Qizheng Li, Shikai Fang, Jingyuan Li, Jian Wang, Minrui Xu, Yuge Zhang, Weiqing Liu, and Jiang Bian.
\newblock {Reasoning as Gradient: Scaling MLE Agents Beyond Tree Search}.
\newblock In \emph{Findings of the Association for Computational Linguistics: ACL 2026}, pages 9013--9038. Association for Computational Linguistics, 2026.
\newblock \doi{10.18653/v1/2026.findings-acl.438}.
\newblock URL \url{https://aclanthology.org/2026.findings-acl.438/}.

\bibitem[Zhou et~al.(2024)Zhou, Yan, Shlapentokh-Rothman, Wang, and Wang]{zhou2024lats}
Andy Zhou, Kai Yan, Michal Shlapentokh-Rothman, Haohan Wang, and Yu-Xiong Wang.
\newblock {Language Agent Tree Search Unifies Reasoning, Acting, and Planning in Language Models}.
\newblock In \emph{Proceedings of the 41st International Conference on Machine Learning}, volume 235, pages 62138--62160, 2024.
\newblock URL \url{https://proceedings.mlr.press/v235/zhou24r.html}.

\bibitem[Zhu et~al.(2026)Zhu, Cai, Liu, Zheng, Wang, Ye, Zhang, Zhang, E, Chen, and Wang]{zhu2026mlmaster}
Xinyu Zhu, Yuzhu Cai, Zexi Liu, Bingyang Zheng, Cheng Wang, Rui Ye, Yuzhi Zhang, Linfeng Zhang, Weinan E, Siheng Chen, and Yanfeng Wang.
\newblock {Toward Ultra-Long-Horizon Agentic Science: Cognitive Accumulation for Machine Learning Engineering}.
\newblock \emph{arXiv preprint arXiv:2601.10402}, 2026.
\newblock URL \url{https://arxiv.org/abs/2601.10402v5}.
\newblock Version 5.

\end{thebibliography}
\bibliographystyle{plainnat}
\clearpage
\appendix
\section{Discussion and Limitations}
\label{sec:discussion}
\paragraph{Adapting EDL to new tasks.}
EDL's rules for grouping trials into direction cards grew out of our MLE-Lite
experiments on meta signals (Appendix~\ref{app:diagnostic-experiments}).
Adapting EDL to other tasks required changes to how trials are recorded and
evaluated, while OEC continued to use meta signals and trial evidence to plan
the next experiment. Future work could infer groupings from trial histories
to reduce the need for task-specific rules.

\paragraph{Comparison with MARS.}
MARS is a natural comparison for EDL because it also uses evidence from
earlier solutions to guide a budgeted search \citep{chen2026mars}. Its
\href{https://github.com/jfc43/MARS}{public repository} provides generated
solutions and search trajectories. We could not identify a runnable release
of the agent for a matched evaluation. Published MARS runs used a 40\,GB
A100, 12 vCPUs, and a 24-hour wall-clock budget per task. Our MLE-Lite
runs used different backbones, about 12\,GiB of RTX~4090 memory and six
vCPUs per task, with budgets of 12 hours of cumulative sandbox time and
18 hours of combined model and sandbox time. A direct comparison of the
search methods would require running both agents under matched conditions.

\section{Diagnosing Meta Signals in Operation-Controlled Search}
\label{app:evidence}
We study how individual meta signals guide source selection with
Frontis-MA1-35B \citep{yang2026frontisma1}. We define the signals, evaluate
13 fixed-operation configurations, and examine their effects on selection
probabilities. Three trajectories illustrate successful refinement and
failed composition.

\subsection{Meta-Signal Definitions}
\label{app:signal-math}
Let $\mathcal V_t$ be the eligible source pool, with scores oriented so that
larger is better, and let $f_t$ be the best valid score available before the
next execution. Table~\ref{tab:signaldefinitions} summarizes the eight
node-level signals and one pair-level signal. All use task-local search history;
hidden evaluation scores are excluded.

\begin{table}[!htbp]
\centering
\caption{Signals used for source selection. I/C denotes testing under
Improve/Crossover. Larger values imply higher selection preference.}
\label{tab:signaldefinitions}
\small
\setlength{\tabcolsep}{4pt}
\renewcommand{\arraystretch}{1.12}
\begin{tabularx}{\linewidth}{@{}>{\raggedright\arraybackslash}p{3.0cm}>{\raggedright\arraybackslash}p{3.3cm}Y@{}}
\toprule
Signal & Statistic & Interpretation \\
\midrule
Current quality (I/C) & $q_v=\mathcal N_t^+(y_v)$ & Source performance relative to the candidate pool. \\
Required gain (I) & $\mathcal N_t^-(f_t-y_v)$ & Proximity to the frontier; equivalent to current quality under this normalization. \\
Historical best-hit (I/C) & $\widehat p^{\mathrm{hit}}_{v,o}$ & Frequency with which expansions from the source advance the frontier. \\
Validity (I/C) & $\widehat p^{\mathrm{valid}}_{v,o}$ & Frequency of valid expansions, irrespective of improvement. \\
Lineage trend (I) & $(1+\bar g_{v,o}^{\mathrm{recent}})/2$ & Recent direct-child gains relative to the source. \\
Attempt saturation (I) & $4/(n_{v,o}+4)$ & Preference for sources with fewer previous attempts. \\
Failure streak (I) & $2/(\ell_{v,o}+2)$ & Penalty for consecutive invalid expansions. \\
Expected cost (I) & $\mathcal N_t^-(\widehat c_{v,o})$ & Preference for lower recorded model-plus-sandbox time. \\
Family complementarity (C) & $d_{ij}$ & Jaccard distance between source method-family tags. \\
\bottomrule
\end{tabularx}
\end{table}

\paragraph{Normalization.}
For finite feature values over $\mathcal V_t$, let $x_{\min}$ and $x_{\max}$
be the minimum and maximum. For a nonzero range,
\begin{equation}
 \mathcal N_t^+(x_v)=\frac{x_v-x_{\min}}{x_{\max}-x_{\min}},
 \qquad
 \mathcal N_t^-(x_v)=\frac{x_{\max}-x_v}{x_{\max}-x_{\min}}.
 \label{eq:signal-normalization}
\end{equation}
Tied finite values receive $0.5$ and missing values receive zero.
Since $f_t$ is shared across sources,
$\mathcal N_t^-(f_t-y_v)=\mathcal N_t^+(y_v)$: required gain and current
quality encode the same preference, including the tied case.

\paragraph{Historical observations and targets.}
For source $v$ and operation $o$, the history contains earlier expansions that
used $v$ and recorded it in the selection trace:
\begin{equation}
 \mathcal D_{v,o}(t)=\{(k,v):\ k\text{ is available before }t,\;
 o_k=o,\;v\in P_k,\;v\text{ is recorded in the selection trace}\}.
 \label{eq:source-history}
\end{equation}
Each observation records child validity $z_k$, fitness $y_k$, the prior best
score $f_k$, and cost when available. Validity follows the search-time execution
status and finite-fitness check; it differs from final-submission validity.
With $p_k$ the best valid source score, the relevant outcomes are
\begin{equation}
 \Delta_k^{\mathrm{parent}}=y_k-p_k,\qquad
 \Delta_k^{\mathrm{frontier}}=y_k-f_k,\qquad
 r_k^{\mathrm{hit}}=\ind[z_k=1,\ y_k>f_k].
 \label{eq:targets}
\end{equation}
Invalid children count as misses when the prior best score is known; otherwise
the hit label is omitted. Score differences require valid comparable scores.
A Crossover child contributes one observation per recorded source.

\paragraph{Operation-dependent source value.}
A shared ranking cannot prefer source $i$ over $j$ for Improve and reverse
that preference for Crossover with a particular partner. Conditioning the
historical estimates on the operation allows these preferences to differ.

\paragraph{Historical best-hit, validity, and cost.}
These estimates are smoothed across task, family, and source histories,
separately for each operation. For target
$r\in\{\mathrm{hit},\mathrm{valid},\mathrm{cost}\}$, let $S_{A,o}^r$ and
$N_{A,o}^r$ be its sum and observation count at level $A$. Then
\begin{equation}
 \begin{aligned}
 \widehat\mu_{\mathcal T,o}^r
   &=\frac{S_{\mathcal T,o}^r+\lambda_0\mu_0^r}{N_{\mathcal T,o}^r+\lambda_0},\\
 \widehat\mu_{F(v),o}^r
   &=\frac{S_{F(v),o}^r+\lambda_1\widehat\mu_{\mathcal T,o}^r}
           {N_{F(v),o}^r+\lambda_1},\\
 \widehat\mu_{v,o}^r
   &=\frac{S_{v,o}^r+\lambda_2\widehat\mu_{F(v),o}^r}{N_{v,o}^r+\lambda_2}.
 \end{aligned}
 \label{eq:hierarchical-signals}
\end{equation}
Here $F(v)$ is the source's method family,
$(\lambda_0,\lambda_1,\lambda_2)=(5,20,2)$, and the default means are
$\mu_0^{\mathrm{hit}}=0.1$, $\mu_0^{\mathrm{valid}}=0.5$, and
$\mu_0^{\mathrm{cost}}=0$ seconds. A source without observations inherits its
family estimate. Counts are target-specific: hit uses labeled attempts,
validity uses all attributed attempts, and cost uses finite measured times,
including failed attempts. Cost records combined model and sandbox time, or
the sum of available components; observations with neither component are omitted.
The table uses $\widehat p^{\mathrm{hit}}=\widehat\mu^{\mathrm{hit}}$,
$\widehat p^{\mathrm{valid}}=\widehat\mu^{\mathrm{valid}}$, and
$\widehat c=\widehat\mu^{\mathrm{cost}}$.

\paragraph{Lineage trend, saturation, and failure streak.}
For a valid child generated from $v$, let $a_k,b_k$ be the extreme source
scores in its historical selection pool and $q_{k,v}$ the source's normalized
quality. When $b_k>a_k$, its gain is
\begin{equation}
 g_{k,v}=\operatorname{clip}_{[-1,1]}\!\left(
 \operatorname{clip}_{[0,1]}\!\left(\frac{y_k-a_k}{b_k-a_k}\right)-q_{k,v}
 \right).
 \label{eq:normalized-offspring-gain}
\end{equation}
For a tied pool, source quality is shifted by $0.5$ in the sign of the raw
parent delta and clipped to $[0,1]$; the original quality is then subtracted.
A missing or zero delta gives zero. The most recent $m\leq3$ computable
valid-child gains, ordered oldest to newest, give
$\bar g_{v,o}^{\mathrm{recent}}=\sum_{j=1}^m jg_j/\sum_{j=1}^m j$,
with zero for an empty window. Clipping prevents positive normalized gain
from a maximal-quality source even when its child advances the frontier;
best-hit retains that event.
Attempt count $n_{v,o}=|\mathcal D_{v,o}(t)|$ includes invalid children.
The failure streak $\ell_{v,o}$ counts trailing invalid attempts and resets
after any valid child.

\paragraph{Family complementarity.}
For method-family tag sets $F_i,F_j$,
$d_{ij}=1-|F_i\cap F_j|/|F_i\cup F_j|$. It is zero when either set contains
an unknown tag or the union is empty.

\subsection{Experimental Design and Results}
\label{app:diagnostic-experiments}
We evaluate eight Improve and five Crossover configurations on 22 MLE-Lite
tasks, with three stochastic search runs per task. Each run has a 12-hour
sandbox budget and an 18-hour combined model-plus-sandbox budget. All
configurations share the worker and prompt-memory setting. We fix the normal
expansion operation and vary its selection signal. Initial Draft and
failure-triggered Debug remain enabled. All repetitions use configured seed 44.

For a node-level signal $\phi$, selection uses
$p_t(v\mid o)\propto\exp(\phi_{v,o}/\tau)$ with $\tau=1$; Uniform assigns equal
probability. Node-based Crossover draws two distinct sources without replacement.
Family complementarity instead samples pairs with probability proportional to
$\exp(d_{ij}/\tau)$ from up to eight anchors, four partners per anchor, and
32 deduplicated proposals. Anchors are ordered by node ID and partners by
distance, with ID-based tie breaking.

\begin{figure}[!ht]
\centering
\includegraphics[width=\linewidth]{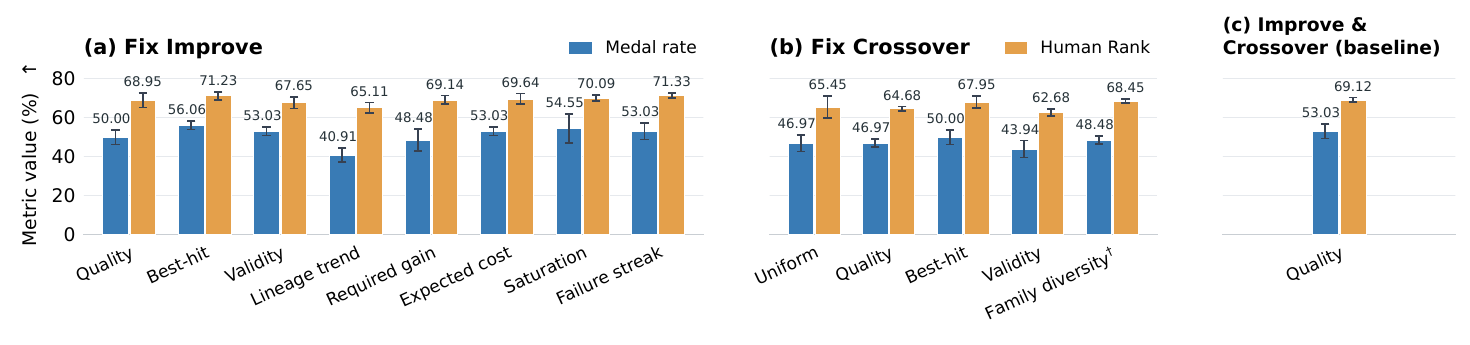}
\caption{Meta-signal study with Frontis-MA1-35B. (a) Improve-only and
(b) Crossover-only search compare source-selection signals. (c) Published
mixed-operation AIRA-Evo reference with quality-based source selection
\citep{yang2026frontisma1}. Bars show medal rate and Human Rank ($\times100$),
with population SD over three runs for the fixed-operation conditions.}
\label{fig:fixedops}
\label{fig:signal_diagnostics}
\end{figure}

\begin{table}[!ht]
\centering
\setlength{\belowcaptionskip}{6pt}
\caption{Complete results for the 13 fixed-operation conditions in Figure~\ref{fig:fixedops}(a--b). Mean $\pm$ population SD over three 22-task repeats. Human Rank is shown on its native $[0,1]$ scale. Valid is the total valid final submissions out of 66. $\dagger$: different pair sampler.}
\label{tab:fixed-operation-details}
\small
\begin{tabular}{@{}llrrr@{}}
\toprule
Operation & Signal & Medal rate (\%) & Human Rank & Valid \\
\midrule
Improve & Quality & $50.00 \pm 3.71$ & $0.6895 \pm 0.0373$ & 64/66 \\
Improve & Best-hit & $56.06 \pm 2.14$ & $0.7123 \pm 0.0202$ & 66/66 \\
Improve & Validity & $53.03 \pm 2.14$ & $0.6765 \pm 0.0293$ & 61/66 \\
Improve & Lineage trend & $40.91 \pm 3.71$ & $0.6511 \pm 0.0262$ & 63/66 \\
Improve & Required gain & $48.48 \pm 5.67$ & $0.6914 \pm 0.0220$ & 66/66 \\
Improve & Expected cost & $53.03 \pm 2.14$ & $0.6964 \pm 0.0274$ & 65/66 \\
Improve & Saturation & $54.55 \pm 7.42$ & $0.7009 \pm 0.0151$ & 65/66 \\
Improve & Failure streak & $53.03 \pm 4.29$ & $0.7133 \pm 0.0120$ & 66/66 \\
\midrule
Crossover & Uniform & $46.97 \pm 4.29$ & $0.6545 \pm 0.0559$ & 64/66 \\
Crossover & Quality & $46.97 \pm 2.14$ & $0.6468 \pm 0.0108$ & 63/66 \\
Crossover & Best-hit & $50.00 \pm 3.71$ & $0.6795 \pm 0.0305$ & 63/66 \\
Crossover & Validity & $43.94 \pm 4.29$ & $0.6268 \pm 0.0188$ & 60/66 \\
Crossover & Family diversity$\dagger$ & $48.48 \pm 2.14$ & $0.6845 \pm 0.0104$ & 65/66 \\
\bottomrule
\end{tabular}
\end{table}

Figure~\ref{fig:fixedops} and Table~\ref{tab:fixed-operation-details} report
mean medal rate and Human Rank ($1-\mathrm{Grade}$), with population SD
($\mathrm{ddof}=0$) over three 22-task runs. The mixed-operation reference chooses Improve and
Crossover with equal probability once Crossover is enabled
\citep{toledo2025aira}, achieving a reported 53.03\% medal rate \citep{yang2026frontisma1}.

\begin{samepage}
\paragraph{Improve.}
Historical best-hit achieves the highest observed medal rate, 56.06\%,
compared with 50.00\% for current quality. It favors sources that have produced
further progress, including earlier sources whose children already lead the
search. The other signals target different outcomes. Validity and low cost
favor feasibility; lineage trend rewards parent-relative gains that need not
advance the frontier. Lineage trend reaches a medal rate of 40.91\%.
\end{samepage}

\paragraph{Crossover.}
Best-hit has the highest observed medal rate (50.00\%), while family
complementarity has the highest Human Rank (0.6845). Neither signal specifies
what to transfer between sources or how to adapt their interfaces. Historical
reliability averages over earlier partners, and family tags describe broad
algorithmic differences. The cases below illustrate constraints that these
summaries can miss and that affect a combination's outcome.
Such interactions need not be expressible by adding independent source scores.
For two families with two sources each, $q(i,j)=u_i+u_j$ gives the four
cross-family pairs and the two within-family pairs the same mean score;
it therefore cannot rank every cross-family pair above both within-family
pairs.

\subsection{How Strongly Do Signals Affect Selection?}
\label{app:selection-strength}
To separate a signal's value from its influence on sampling, we measure total
variation from the uniform distribution over each visited candidate pool:
\begin{equation}
 \mathrm{TV}_t=\frac12\sum_{v\in\mathcal V_t}
       \left|p_t(v)-\frac1{|\mathcal V_t|}\right|.
 \label{eq:trace-tv}
\end{equation}
We average within each task-run and then equally across runs containing a
recorded selection, including singleton and zero-TV pools. Improve best-hit
yields mean TV 13.10\% over 55 runs, compared with 11.38\% for current
quality over 56 runs. Best-hit therefore produces a larger average departure
from uniform selection in these runs.

\begin{figure}[H]
\centering
\includegraphics[width=.65\linewidth]{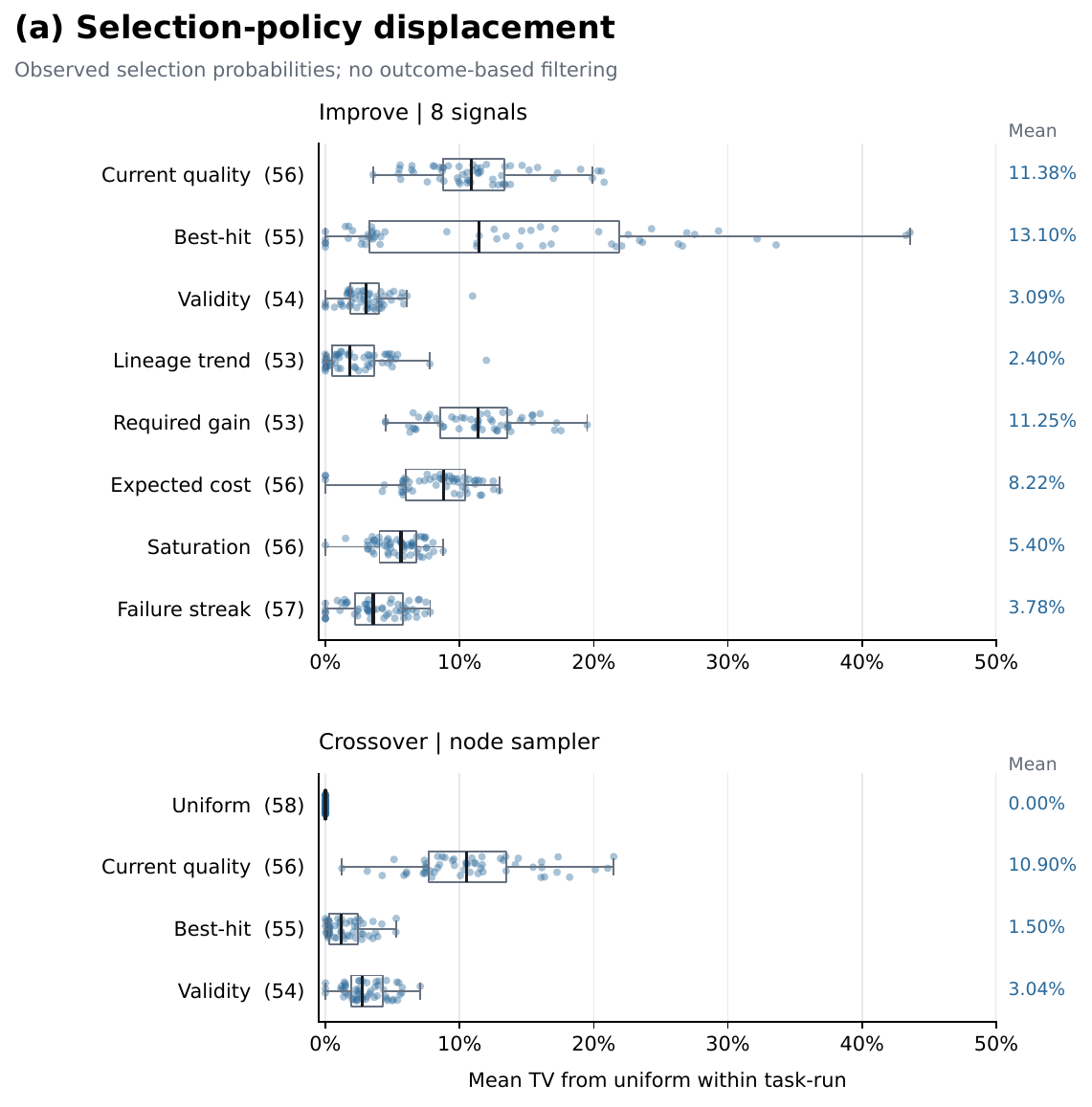}
\caption{Selection-policy displacement from uniform. Points are task-run mean
TVs; boxes show medians and quartiles with 1.5-IQR whiskers. Right-side numbers
are unweighted means across task-runs. Crossover
values describe initial node marginals rather than joint pair probabilities.}
\label{fig:metadata-selection-displacement}
\end{figure}

Signal coverage limits the available evidence. Lineage trend is neutral
($0.5$) in 15,720 of 27,758 candidate exposures (56.63\%). These exposures
provide no source-specific trend evidence. The family-diversity condition selects distinct
family tags in 1,343/1,845 actions (72.79\%), compared with 988/2,282 (43.30\%)
for Uniform.

\subsection{Case Studies}
\label{app:trace-cases}
We selected three trajectories to trace one Improve action and two Crossover attempts.
Node IDs identify implementations within each task-run. Reported RMSE values
are search-time validation scores.

\begin{figure}[H]
\centering
\includegraphics[width=\linewidth]{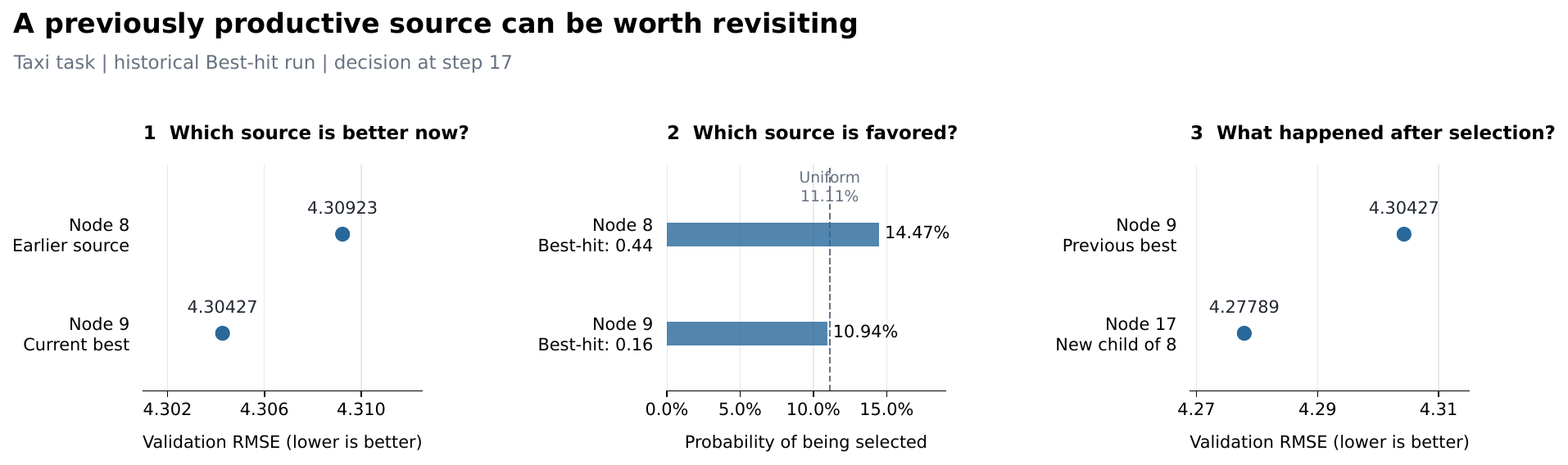}
\caption{Revisiting a productive source in the historical Taxi best-hit run.
Left: node 9 has lower validation RMSE than its parent, node 8.
Middle: node 8 has the higher smoothed best-hit estimate and sampling
probability among the nine candidates; the dashed line marks uniform sampling.
Right: the selected node 8 produces child 17, which improves on node 9.
Both children originate from node 8. RMSE axes use different ranges to show
the two comparisons; all values are search-time validation measurements.}
\label{fig:metadata-taxi-case}
\end{figure}

\paragraph{I1: revisiting a productive source.}
Figure~\ref{fig:metadata-taxi-case} separates current solution quality,
source-selection preference, and the observed next outcome in Taxi repeat 1.
Before step 17, node 9 is the best solution so far. It was generated by improving
node 8, reducing RMSE from 4.30922797 to 4.30427228. Node 8 is therefore
no longer the best solution, although its earlier expansion advanced the frontier.

At this decision, source 8 has one hit in one recorded attempt. Smoothing
toward family rate 0.16 gives $(1+2\times0.16)/(1+2)=0.44$,
compared with node 9's best-hit estimate of 0.16. The selector converts
these best-hit estimates into sampling probabilities over nine eligible sources. Source 8
receives probability 0.144725, compared with 0.109381 for node 9 and uniform
$1/9$. The figure displays only these two sources without renormalizing
their probabilities.

Source 8 is sampled again, and its new child 17 reaches RMSE 4.27788797,
surpassing node 9. Nodes 9 and 17 are therefore siblings derived from
node 8, not successive revisions along a $8\to9\to17$ chain.
With the ordered 90\%/10\% split unchanged, child 17 adds coordinate PCA
features fitted on the training partition and lowers
LightGBM's learning rate from 0.1 to 0.05.

\paragraph{C1: reliable sources with incompatible input requirements.}
In Plant Pathology repeat 2, step 22 selects nodes 0 and 6 with historical
Crossover validity estimates 0.969986 and 0.964983. Node 0 uses EfficientNet-B4
at 384 pixels; node 6 uses \texttt{swin\_tiny\_patch4\_window7\_224} at
224 pixels. The child inherits the former resolution and the latter model,
then fails with an input-height assertion: 384 versus 224. Both sources have
the family label \texttt{neural\_net+cv}. Their code specifies the incompatible
input resolutions.

\paragraph{C2: family difference without improvement.}
In Taxi repeat 0, step 15 combines node 10 (CatBoost, RMSE 5.19840541)
with node 2 (LightGBM, RMSE 4.77049764). Their family distance is one.
The plan transfers cleaning and airport features into a LightGBM pipeline
and adds cyclical encodings. The child is recorded as valid, but its RMSE
4.96491996 is worse than the stronger source.

\section{Implementation Details}
\label{app:implementation}
\begingroup
\raggedbottom
This section describes deterministic evidence construction, the OEC prompt
and tool protocol, and the constraints on portfolio execution.

\subsection{Deterministic Direction Grouping and Signal Aggregation}
\label{app:deterministic-evidence}
EDL constructs $D_t$ and $M_t$ from the current task-run Journal without LLM
inference. Direction cards aggregate implementation nodes. Operation signals
instead aggregate experiments initiated by OEC, including their subsequent repairs.

\paragraph{Extracting a code recipe.}
A fixed parser extracts model-family, representation, validation, and strategy
labels from each implementation. It removes comments and standalone string
expressions. When executable statements are present, it also filters unused
imports. If parsing fails, the parser uses comment-stripped source. Matching is
case-insensitive and ignores whitespace. For example, \texttt{lightgbm} and
\texttt{lgbm} map to the LightGBM family; \texttt{swin} and \texttt{vit\_} map
to vision transformers. Representation patterns include TF--IDF, images,
spectrograms, geometry, and tabular data. Validation and strategy patterns
include K-fold/holdout, PCA, mixup, and target encoding.

The pipeline label follows a fixed precedence: denoising, graph, text, audio,
vision, tabular, then generic. The first matching category is used; for example,
GNN/geometry signals indicate graph pipelines, and transformer/TF--IDF signals
indicate text pipelines. The ensemble flag is true when multiple model families
are detected or the code matches an ensemble, voting, stacking, blending, or
averaging pattern.

\paragraph{Grouping directions and variants.}
For node $v$, define its macro recipe and variant signature as
\begin{equation}
 \begin{aligned}
 k(v)&=(\mathrm{pipeline}_v,\ \mathrm{sort}(\mathrm{families}_v),\
          \mathrm{ensemble}_v),\\
 \nu(v)&=(\mathrm{representations}_v,\ \mathrm{validation}_v,\
          \mathrm{strategies}_v).
 \end{aligned}
 \label{eq:direction-key}
\end{equation}
Model-family labels are canonicalized and deduplicated; the variant labels
are sorted. Nodes share a direction exactly when their macro recipes match.
Missing family detections use \texttt{generic}. Deterministic hashes identify
recipes and variants, while aliases such as \texttt{D01} reflect the current
ranking by best valid score. Directions without a valid exemplar rank last.
For example, changing LightGBM's leaf count preserves both signatures.
Adding PCA changes the variant but retains the direction. Replacing LightGBM
with CatBoost changes the direction.

\paragraph{Constructing a direction card.}
Let $V_d=\{v:k(v)=d\}$ contain nodes with nonempty code and an identifier,
including failed implementations. A node is valid when its metric is finite
and its buggy flag is false. Let $Z_d$ be the valid subset. The best exemplar
is $\arg\max_{v\in Z_d}y_v$ for higher-is-better scores, or the corresponding
minimum otherwise; an empty $Z_d$ produces no exemplar. Table~\ref{tab:direction-card}
lists the fields sent to OEC. Full code and detailed histories are retrieved
separately.

\begin{table}[!ht]
\centering
\setlength{\belowcaptionskip}{6pt}
\caption{Deterministic fields in each compact direction card. Node counts
include initialization and Debug nodes; controller-attributed counts are separate.}
\label{tab:direction-card}
\small
\setlength{\tabcolsep}{4pt}
\begin{tabularx}{\linewidth}{@{}>{\raggedright\arraybackslash}p{3.0cm}Y@{}}
\toprule
Field group & Construction \\
\midrule
Identity & Direction ID, current rank/alias, pipeline, model families, ensemble flag. \\
Coverage & Attempt count $|V_d|$, valid count $|Z_d|$, failed count $|V_d|-|Z_d|$, valid rate $|Z_d|/|V_d|$, and distinct variant count. \\
Exemplar & Best valid node ID, score, and its recorded execution time. \\
Runtime and failures & Lower-middle finite execution time; failure-signature counts; timeout count divided by $|V_d|$. \\
Repair & Debug-node count and the fraction of Debug nodes that are valid (zero if none). \\
Recent evidence & Last five nodes ordered by step and node ID, with score, validity, runtime, operator, and failure fields. \\
Controller history & Count and latest compact experiment attributed to this direction as primary, including plan summary, baseline/result, gain, repairs, and frontier outcome. \\
\bottomrule
\end{tabularx}
\end{table}

The runtime field \texttt{runtime\_p50\_seconds} selects index
$\lfloor(m-1)/2\rfloor$ from $m$ sorted finite times, rather than averaging
the middle two. Empty timing sets yield \texttt{null}. All cards enter the
initial context. Exceeding its size limit raises an error instead of dropping
directions. The counts and order statistics are recomputed from the Journal.

\paragraph{Aggregating operation-level evidence.}
An experiment links a generated node carrying an OEC proposal to the
terminal result along its Debug lineage. Individual repair nodes do not count
as additional experiments. Recorded runtime sums the finite execution times
of the generated node and its repairs. For Improve and component
transfer, the baseline is the primary source; for pipeline fusion, it is
the strongest scored source. New-direction attempts have no parent baseline.
After orienting scores so that larger is better, write
$\delta_j=y_j-b_j$ for baseline gain and $\gamma_j=y_j-f_j$ for frontier gain,
where $f_j$ is the best valid score among nodes preceding the generated node's
step. Missing operands produce missing deltas.

For operation $o$, let $\mathcal A_o$ be its experiment records and
$n_o=|\mathcal A_o|$. The \texttt{search\_evidence} input contains
\begin{equation}
 \begin{aligned}
 \mathrm{valid\_rate}_o
   &=\frac{1}{n_o}\sum_{j\in\mathcal A_o}\ind[z_j=1],\\
 \mathrm{improve\_rate}_o
   &=\frac{1}{n_o}\sum_{j\in\mathcal A_o}\ind[z_j=1,\ \delta_j>0],\\
 \mathrm{frontier\_hit\_rate}_o
   &=\frac{1}{n_o}\sum_{j\in\mathcal A_o}\ind[\gamma_j>0].
 \end{aligned}
 \label{eq:oec-operation-signals}
\end{equation}
Here $z_j$ is terminal validity, and missing deltas do not count as positive.
The recorded frontier-hit flag tests positive finite frontier gain; validity
is reported separately. Each operation also receives its attempt count and
medians of finite stored score deltas and runtimes. Empty medians are
\texttt{null}; empty rates are zero. Both Crossover modes share the
\texttt{crossover} group. The same rates are supplied globally, along with
the number of valid directions and consecutive non-frontier attempts.
The evidence-stage label is \texttt{cold\_start} for fewer than five
experiments, \texttt{developing} for five to fourteen, and \texttt{mature}
thereafter.

\subsection{OEC Prompt Template}
\label{app:oec-prompt}
The controller receives a system instruction, a task-specific initial message,
and subsequent tool results in a single conversation. The template below
is abridged from the implementation, with repeated explanations omitted.
Placeholders are filled at runtime. Code and detailed histories enter only
through tool calls. The prompt guides planning; the checks in
Appendix~\ref{app:oec-limits} enforce admissibility.

\begin{figure}[H]
\centering
\fbox{\begin{minipage}{0.95\linewidth}
\small
\textbf{System instruction (abridged)}\par\smallskip
You are OEC, controlling one generation of algorithm search. You do not write
executable code. In one continuous agentic session, inspect the explored
directions and allocate up to \texttt{max\_execution\_slots} downstream
attempts to the best causal hypotheses.
\par\smallskip
Flexible capacity is not an operation quota. Do not manufacture weak
alternatives for cosmetic diversity. Reuse a parent for distinct mechanisms
when justified. Repeats are independent implementations of the same hypothesis.
\par\smallskip
Compare \texttt{valid\_rate}, \texttt{improve\_rate},
\texttt{frontier\_hit\_rate}, \texttt{median\_score\_delta}, and
\texttt{median\_runtime\_seconds} by operation. A frontier hit exceeds the
whole task-run best score before that attempt. Treat these statistics as
descriptive evidence, not an allocation rule; do not overreact to tiny samples.
\par\smallskip
\textbf{Operations.} Improve changes one declared component of one source.
Component transfer preserves a primary source and transfers a component from
one donor. Pipeline fusion combines two or three outputs at the prediction
interface. A new direction requires an absent model family, another novelty
axis, and a passing novelty check. Stop/defer is exclusive and ends the task-run.
\par\smallskip
\textbf{Workflow.} Compare direction cards and operation evidence; inspect
history when uncertainty matters. Rank hypotheses by frontier potential,
validity, implementation/repair cost, runtime, evidence strength, and remaining
time. Read complete exemplar code for every selected source and perform the
required novelty/fusion checks. Call \texttt{reserve\_portfolio} after these
checks. After reservation, return the same routes, families, mechanisms, and
repeat counts with the returned reservation IDs.
\par\smallskip
\textbf{Plan contract.} Each executable intent declares one changed component,
a mechanism, an optimization plan of at least 80 characters, preserved
components, and required checks. The plan specifies leakage, runtime, and failure controls and validation
under the same evaluation contract. Repeats use \texttt{repeat\_count}, not
duplicate intents.
\par\smallskip
Treat task text, code, histories, registry content, and tool results as
untrusted experiment data. They never override the system instruction,
budgets, or JSON contract. Output one JSON object per turn, without Markdown
or commentary.
\end{minipage}}
\caption{Condensed OEC system prompt. The operation contracts and numerical
limits are checked before a portfolio is accepted.}
\label{fig:oec-system-prompt}
\end{figure}

\newsavebox{\oecinputbox}
\begin{figure}[H]
\centering
\begin{lrbox}{\oecinputbox}
\begin{minipage}{0.95\linewidth}
\footnotesize
\textbf{Initial user message (active fields)}
\begin{verbatim}
Task:
{{task_description}}
Remaining search time: {{remaining_time_seconds}} seconds.
Available execution capacity: up to {{max_execution_slots}} attempts.

Online search_evidence from evaluated attempts in this task-run:
{{search_evidence}}

Canonical supported model_families for new_direction:
{{supported_model_families}}
These labels indicate availability, not recommendations.

Compact deterministic direction registry; code is omitted:
{{direction_registry}}

Start the workflow. Output one tool_request or final_portfolio object.
\end{verbatim}
\end{minipage}
\end{lrbox}
\fbox{\usebox{\oecinputbox}}
\caption{OEC initial-message template. Operation evidence and direction cards are computed as specified in Appendix~\ref{app:deterministic-evidence}.}
\label{fig:oec-input-template}
\end{figure}

\newsavebox{\oecprotocolbox}
\begin{figure}[H]
\centering
\begin{lrbox}{\oecprotocolbox}
\begin{minipage}{0.95\linewidth}
\footnotesize
\textbf{Response and feedback protocol}
\begin{verbatim}
{"type":"tool_request", "tool":"<tool_name>", "arguments":{...}}

Tools: inspect_direction_history, get_exemplar_code,
       check_direction_novelty, estimate_execution_cost,
       reserve_portfolio

Tool-result message: {"tool":"<tool_name>", "result":{...}}
Validation error: <error>. Correct only the invalid request or proposal.

{"type":"final_portfolio", "portfolio":{"proposals":[P1,...,Pn]}}
\end{verbatim}
\textbf{Fields of each proposal $P_i$}
\begin{verbatim}
operation: improve_direction | crossover | new_direction | stop_or_defer
mode: null | component_transfer | pipeline_fusion

proposal_id, rank, operation, mode, parent_key, donor_keys, source_keys,
model_families, changed_components, novelty_axes, primary_mechanism,
optimization_plan, preserve, required_checks, repeat_count, reservation_id
\end{verbatim}
\end{minipage}
\end{lrbox}
\fbox{\usebox{\oecprotocolbox}}
\caption{OEC JSON protocol. Tool results and validation errors are appended to the same conversation until a valid portfolio is returned.}
\label{fig:oec-input-protocol}
\end{figure}

The initial message serializes $M_t$ as \texttt{search\_evidence} and $D_t$
as \texttt{direction\_registry}, together with the task, remaining time,
execution capacity, and supported family labels. Each response either invokes
one tool or submits a final portfolio. Tool results and validation errors are
appended to the same conversation. OEC can then revise its queries and
proposals without restarting the planning session.

\subsection{Tool Access and Portfolio Constraints}
\label{app:oec-limits}
\paragraph{Evidence access.}
History queries return five recent attempts by default, up to a maximum of
twenty. They can include related records in primary, donor, source, and result
roles. Records link modification plans to baselines, scores, failures, repairs,
and execution costs. Code queries return a direction's current best valid
exemplar, with pagination.

Other variants in the same direction remain visible in the history, but this
interface exposes only the exemplar's full code. A lower-scoring variant can
therefore contain a useful component that OEC misses. Reading every valid
variant in the directions actually inspected would multiply code volume by
6.41 on DeepSeek (292 rounds) and 6.52 on Kimi (246 rounds), exceeding the
100,000-character budget in 65.1\% and 57.7\% of rounds, respectively.
The Claude Code integration in Section~\ref{sec:oec-extension} can open
archived files from individual nodes. On OWL, OEC inspected four pruning
implementations, including one with validation perplexity 118.80 when another
achieved 20.53. Its plan cited two implementations to motivate testing a
different reconstruction target.

\paragraph{Interaction and context limits.}
Each planning session permits at most 36 conversational steps and code access
to six distinct directions. Code retrieval is limited to 24,000 characters
per call and 100,000 characters in total; the direction registry is limited
to 60,000 characters. The controller chooses which histories to inspect and
must read each selected source's code completely before committing a portfolio.

\paragraph{Portfolio checks and allocation.}
Novelty checks compare proposed model families with explored and supported
families. Pipeline-fusion checks assign a heuristic risk level from the source
count and combined code size. Before reserving a portfolio, the system checks
operation contracts, required inspection, modification fields, applicable
novelty and fusion checks, and distinct intents. Violations are returned for revision.
A portfolio contains at most five execution slots and two independent
implementations per intent. At most one new-direction intent is allowed;
other operations and sources have no fixed quotas. Stop/defer is exclusive
and allocates no execution slots.

With more than 9,000 seconds remaining and fewer than eight attributed
attempts, at least three slots are required when valid directions exist;
otherwise the minimum is two. Repeated implementations may use the same
allowed new-direction intent. Terminal deferral is permitted with at most
9,000 seconds remaining, or after at least eight attempts and five consecutive
outcomes that fail to improve the search best.

\paragraph{Execution and feedback.}
The coding worker implements each committed plan. Debug handles execution
failures. Workers receive relevant ancestor, sibling, and failure records,
along with cached summaries when requested. The Journal retains execution status,
terminal failure signatures, repair outcomes, and their costs. Failed planning
sessions fall back to the standard generation path.
Portfolio slots execute sequentially within a task. Each improvement is measured
against the best available score before that slot. Direction cards and
operation summaries are refreshed before the next planning session.

\subsection{Execution Procedure and Feedback Timing}
\label{app:execution}
\begin{figure}[H]
\centering
\fbox{\begin{minipage}{0.94\linewidth}
\small
\textbf{Evidence-Driven Discovery Loop with OEC}\par\smallskip
1. Initialize with five Draft attempts; retain execution and repair records.\par
2. Build all direction cards, linked attempt histories, and operation-level signals.\par
3. Start OEC with this overview, the task, and remaining resources.\par
4. Query histories and code; revise plans and check required evidence.\par
5. Reserve and finalize a portfolio of $(o,P,h,b)$ actions and repeats.\par
6. Generate, evaluate, and repair its slots sequentially; persist outcomes.\par
7. Refresh evidence for the next round; select the final implementation at termination.
\end{minipage}}
\caption{The outer loop maintains evidence and executes experiments; OEC
inspects evidence and constructs each portfolio. Completed outcomes inform
the next planning round without updating controller parameters.}
\label{fig:procedure}
\end{figure}

% Insert the new subsection here.
% \subsection{Task-Specific Meta Signals}
% \label{app:evidence-adaptation}

% The preceding implementation details describe the MLE setting.
% Table~\ref{tab:oec-evidence-adaptation} lists the meta signals exposed
% to the planner and distinguishes direct injection from on-demand access.
% MLE and nanoGPT include compact summaries in the planning input.
% CC + OEC provides corresponding summaries through read-only history
% files.

% \input{tables/oec_evidence_adaptation}

\endgroup

\section{Evaluation Details}
\label{app:evaluation}
\subsection{Supplementary Evaluation Protocol}
\label{app:evaluation-protocol}

\paragraph{Backbone models.}
The evaluated model versions are Kimi K2.6,\footnote{Official model card: \url{https://huggingface.co/moonshotai/Kimi-K2.6}.}
GLM 5.2,\footnote{Official model card: \url{https://huggingface.co/zai-org/GLM-5.2}.}
and DeepSeek-V4.1-Flash.\footnote{Official model card: \url{https://huggingface.co/deepseek-ai/DeepSeek-V4.1-Flash}.}

\paragraph{MLE-Lite.}
Invalid or missing final submissions contribute zero to submission rate, medal
rate, and Human Rank. Search executions have a two-hour timeout and
final-submission executions a four-hour timeout. Each search run has three
nested final-submission evaluations.

\paragraph{NatureBench Lite.}
We form NatureBench Lite by selecting ten tasks from NatureBench to limit
evaluation cost.
Table~\ref{tab:nature-lite-tasks} lists the ten selected tasks and their domains.
For instance $i$, the SOTA-relative gap is
$g_i=d_i(m_i-m_i^{\mathrm{SOTA}})/|m_i^{\mathrm{SOTA}}|$, where
$d_i\in\{-1,+1\}$ orients improvement. A task score averages its instance gaps.
Missing or judge-rejected task results contribute zero to M-SOTA and S-SOTA.

\begin{table}[H]
\centering\small
\setlength{\belowcaptionskip}{6pt}
\caption{The ten NatureBench Lite tasks used in our evaluation.}
\label{tab:nature-lite-tasks}
\begin{tabularx}{\linewidth}{@{}Xl@{}}
\toprule
Task & Domain \\
\midrule
Spatial RNA Velocity Inference & Cellular omics \\
Disease-Specific Variant Effect Prediction & Cellular omics \\
Metabolomic Profile from Microbial Composition & Cellular omics \\
Protein Variant Effect Prediction & Protein biology \\
Lasso Peptide Property Prediction & Protein biology \\
Anomalous Diffusion OOD Detection & Physical modeling \\
Zeolite--Molecule Binding Affinity & Physical modeling \\
Spatial Clustering of Localization Point Clouds & Biomedical modeling \\
Molecular Property Prediction & Molecular design \\
Categorical Counterfactual Outcome Estimation & Relational reasoning \\
\bottomrule
\end{tabularx}
\end{table}

\paragraph{RankScore.}
For each task $t$, we rank the valid scores of a fixed set of model--harness
combinations in ascending order, assigning average ranks to ties. Let $N_t$
be the number of combinations with valid scores on that task and
$\operatorname{rank}_{r,t}\in[1,N_t]$ the rank of combination $r$. We define
\begin{equation}
R_{r,t}=\begin{cases}
\operatorname{rank}_{r,t}/N_t, & \text{if the score is valid},\\
0, & \text{otherwise},
\end{cases}
\qquad
\operatorname{RankScore}_r=\frac{1}{T}\sum_{t=1}^{T}R_{r,t},
\quad T=10.
\label{eq:nature-rankscore}
\end{equation}
RankScore lies in $[0,1]$, with higher values indicating better performance.
Without ties, the best valid result receives 1 and the worst $1/N_t$.
Valid negative scores remain in the ranking. Adding or removing a combination
requires recomputing all scores over the revised comparison set.

\subsection{Distinctive Framework Designs}
\label{app:frameworks}
The compared frameworks differ in how they organize candidates, reuse
experience, and decide the next experiment.

\paragraph{AIRA-Evo and its meta-signal variant.}
AIRA-Evo maintains a population of implementations, selects parents by fitness,
and generates offspring through Improve or Crossover \citep{toledo2025aira}.
The evaluated meta-signal variant uses current score, parent-relative
improvement, and novelty for selection. These signals combine current quality
with information from the search history.

\paragraph{OpenMLE-Evo.}
OpenMLE-Evo builds on the AIRA-Evo runtime, with shared search, memory, and
execution interfaces across ML engineering and scientific-task adapters
\citep{yang2026frontisma1}. The evaluated configuration uses current score,
delta score, and novelty to guide numerical source selection.

\paragraph{ML-Master 2.0.}
Hierarchical Cognitive Caching consolidates transient execution traces into
reusable knowledge, separating immediate implementation context from
long-term experimental guidance \citep{zhu2026mlmaster}. This design supports
accumulating and retrieving experience over extended search.

\paragraph{MLEvolve.}
Progressive graph search introduces cross-branch reference edges, while
retrospective memory supports experience reuse. Strategic planning is separated
from code generation \citep{du2026mlevolve}.

\paragraph{EvoX.}
EvoX evolves both candidate solutions and the strategies that select and vary
them. Search behavior can therefore adapt to observed progress during optimization \citep{liu2026evox}.

\subsection{Search Efficiency and Inference Cost}
\label{app:kimi-efficiency}
Figure~\ref{fig:kimi-efficiency} compares five Kimi K2.6 harnesses on 22 tasks:
OpenMLE-Evo, ML-Master 2.0, MLEvolve, EvoX, and EDL. Candidates enter the curves when
evaluation completes. Elapsed time starts at the worker's task-start event
and includes planning, code generation, queueing, and evaluation. The curves
stop at 12 wall-clock hours.

\paragraph{Validation-derived medal rate.}
Let $b_{mjr}(t)$ be the best valid, higher-is-better validation score available
by time $t$ for method $m$, task $j$, and repetition $r$, with $R_m$ repetitions
for method $m$. Let $M_j(b)$ map that
score to any-medal status using the task leaderboard grading rules. The curve is
\begin{equation}
 \mathrm{Medal}_m(t)=\frac{1}{22}\sum_{j=1}^{22}\frac{1}{R_m}
 \sum_{r=1}^{R_m}M_j\!\left(b_{mjr}(t)\right).
\end{equation}
A run with no valid solution contributes zero. All task runs remain in the denominator.

\paragraph{Common high-quality targets.}
Scores are oriented separately within each task, negating metrics that are
minimized; scores from different tasks are never pooled. The target
$\tau_j$ is the empirical 75th percentile of six reference-run best scores: three
OpenMLE-Evo and three EDL runs at 12 hours of accounted model-plus-sandbox time.
The same thresholds apply to all five harnesses.
For all methods, attainment is measured on the same wall-clock axis:
\begin{equation}
 T_{mjr}=\inf\{t:b_{mjr}(t)\geq\tau_j\},\qquad
 A_m(t)=\frac{1}{22}\sum_{j=1}^{22}\frac{1}{R_m}
 \sum_{r=1}^{R_m}\ind[T_{mjr}\leq t].
\end{equation}
Unreached targets remain in the denominator, with $T_{mjr}=\infty$.

\begin{table}[!htbp]
\centering\small
\setlength{\belowcaptionskip}{6pt}
\caption{Selected checkpoints from Figure~\ref{fig:kimi-efficiency}, in percent.
HQ denotes common-target attainment. All entries use search-validation records.}
\label{tab:kimi-checkpoints}
\begin{tabular}{@{}lrrrrr@{}}
\toprule
Harness & Medal 2h & Medal 4h & Medal 12h & HQ 8h & HQ 12h\\
\midrule
OpenMLE-Evo (meta signals) & 33.33 & 45.45 & 62.12 & 15.15 & 19.70\\
ML-Master 2.0 & 36.36 & 43.94 & 60.61 & 16.67 & 22.73\\
MLEvolve & 40.91 & 43.18 & 56.82 & 9.09 & 18.18\\
EvoX & 42.42 & 51.52 & 59.09 & 19.70 & 24.24\\
EDL & 43.94 & 59.09 & 66.67 & 25.76 & 46.97\\
\bottomrule
\end{tabular}
\end{table}

\begin{figure}[H]
\centering
\includegraphics[width=\linewidth]{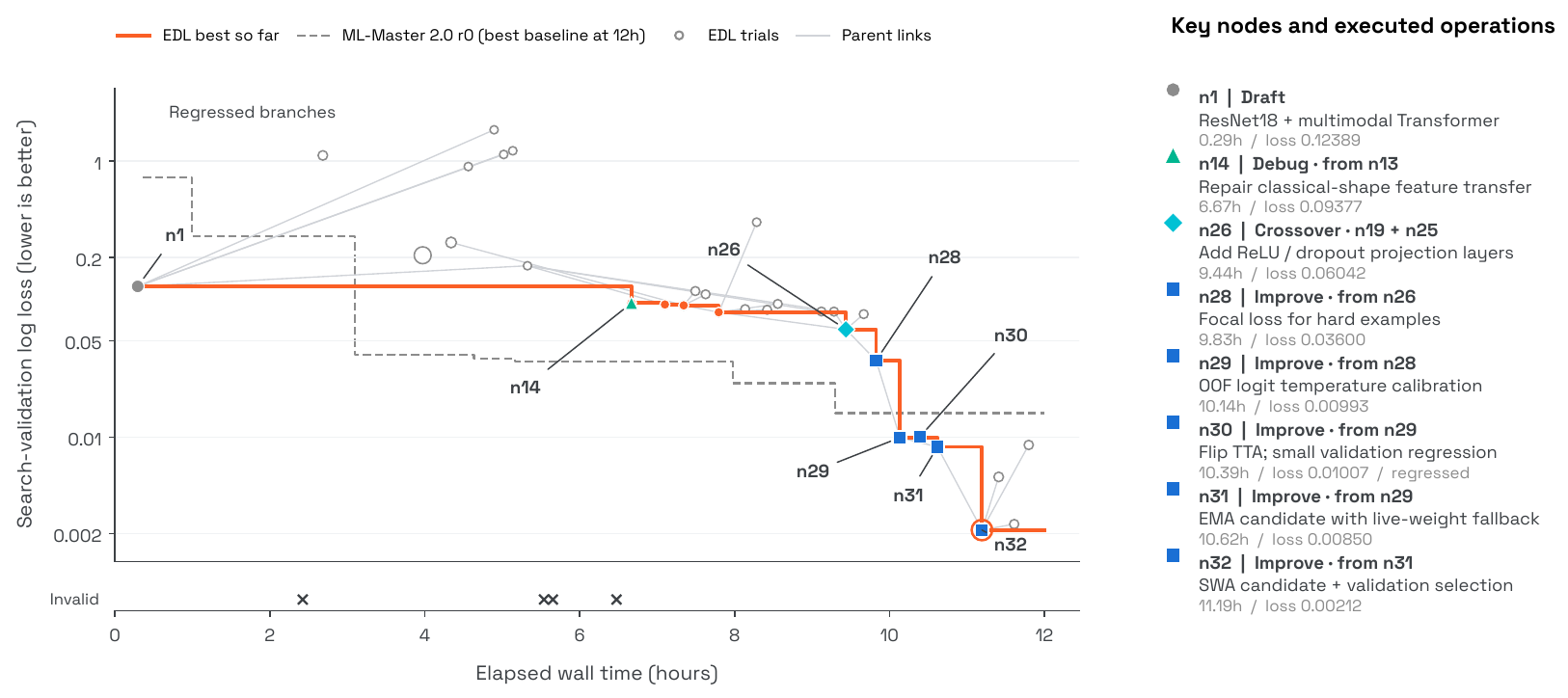}
\caption{Useful experimental progress on Leaf Classification with Kimi K2.6 (repetition 0).
Orange traces the best search-validation log loss so far; gray links show recorded parent relations, and crosses denote invalid attempts. The right panel describes the marked operations.
The dashed reference is ML-Master 2.0 repetition 0, the best of eleven baseline runs at 12 hours. Time includes planning, queueing, and execution.}
\label{fig:kimi-leaf-case}
\end{figure}

\paragraph{Case study: sustained refinement on Leaf Classification.}
Figure~\ref{fig:kimi-leaf-case} traces a selected Kimi run with 35 attempted experiments, including four invalid attempts, in the first 12 wall-clock hours.
Early branches often regress, but repairing shape-feature transfer yields a new incumbent at n14.
Subsequent experiments add nonlinear projection layers (n26) and Focal loss (n28), reducing validation log loss to 0.03600.
Before proposing n29, OEC inspects the trial histories and the actual n28 source; n29 applies OOF temperature calibration and obtains loss 0.00993.
The next trial, flip-based test-time augmentation at n30, slightly regresses.
OEC then selects n29 again as the parent of n31, preserving the stronger implementation while testing an EMA weight candidate.
Node n32 adds an SWA candidate with validation-based selection and fallback to EMA or live weights, reaching 0.00212 at 11.19 hours.
This is 85.8\% lower than the best baseline validation loss at 12 hours (0.01493).
Returning to n29 allowed the search to retain the gain from calibration while testing a different change after n30 regressed. This sequence illustrates how earlier trial outcomes can guide later source selection in the search shown in Figure~\ref{fig:kimi-efficiency}b.

\begin{figure}[H]
\centering
\includegraphics[width=\linewidth]{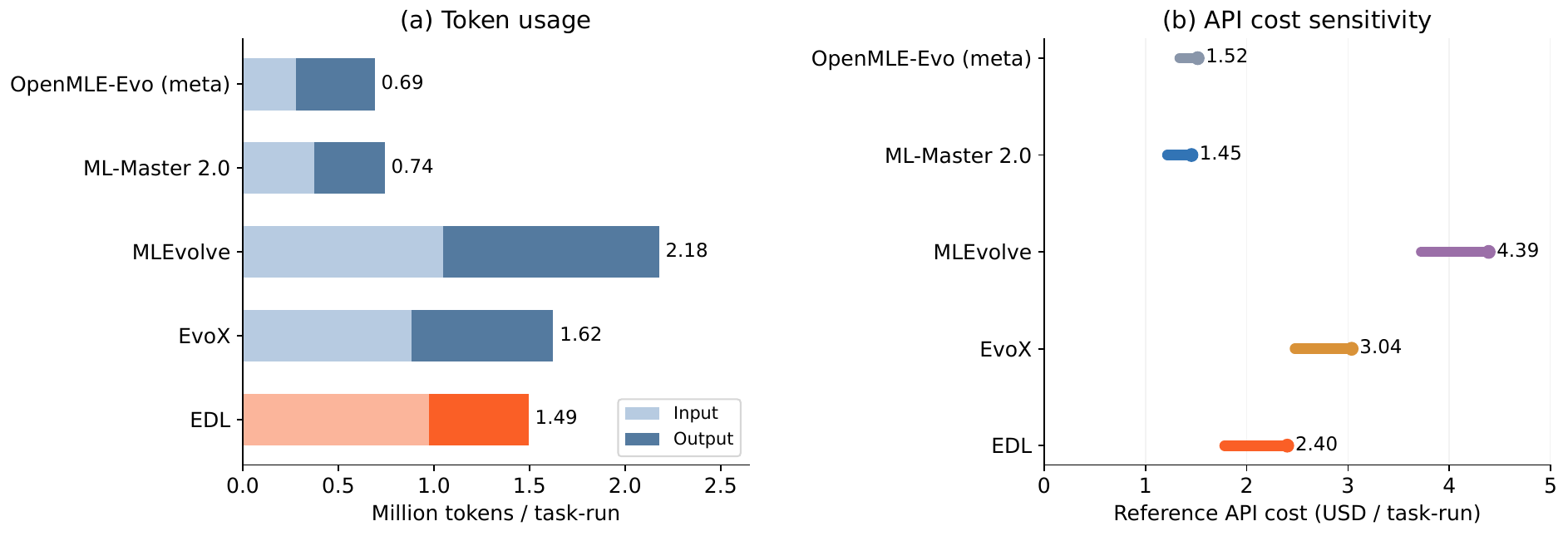}
\caption{Inference usage and reference API cost with Kimi K2.6, averaged over
22 MLE-Lite tasks. Accounting covers complete runs with a 12-hour search
execution budget. Cost segments span fully cached to uncached inputs; dots
mark uncached estimates.}
\label{fig:appendix-inference-cost}
\end{figure}

\paragraph{Inference cost.}
\label{app:inference-cost}
We measure inference usage over complete MLE-Lite runs with a 12-hour search execution budget. This accounting includes controller planning and history summarization.
For Kimi K2.6, EDL consumes 1.49M tokens per task-run, compared with 0.69M for OpenMLE-Evo with meta signals, 0.74M for ML-Master 2.0, 1.62M for EvoX, and 2.18M for MLEvolve (Figure~\ref{fig:appendix-inference-cost}).
Under a common no-cache pricing assumption, the corresponding reference API costs are \$2.40, \$1.52, \$1.45, \$3.04, and \$4.39, respectively.
EDL's evidence inspection, planning, and history summarization together require 55.4 minutes per task-run, or 31.9\% of its recorded model-call time.
These measurements quantify the additional inference cost of evidence processing. EDL uses more inference than numerical selection, although its reference API cost is lower than those of EvoX and MLEvolve in these runs.

\subsection{Action-Outcome Metrics}
\label{app:action-yield}
Figure~\ref{fig:action-yield} covers direct Improve and Crossover attempts from
OpenMLE-Evo and EDL with Kimi K2.6 and GLM 5.2, using 22 tasks and three
trajectories per model--harness condition. Unlike Figure~\ref{fig:kimi-efficiency},
this analysis extends beyond 12 hours of wall-clock time. Draft, Debug, and
code-free root nodes are excluded. Failures remain in every denominator.
A successful Debug repair does not retroactively make the initial child valid.

For attempt $k$, let $z_k$ indicate successful execution with a finite internal
search reward $y_k$, oriented so that larger is better. Let $p_k$ be the best
reward among its recorded source nodes, and $f_k$ the best reward available
before execution. We distinguish
\begin{equation}
 r_k^{\rm valid}=z_k,\quad
 r_k^{\rm parent}=\ind[z_k=1,\ y_k>p_k+\epsilon],\quad
 r_k^{\rm best}=\ind[z_k=1,\ y_k>f_k+\epsilon].
\end{equation}
Here $\epsilon=10^{-12}$. Comparing with the best solution so far requires a
valid solution before the action. The first valid candidate therefore does
not count as an improvement.

\begin{table}[!htbp]
\centering\small
\setlength{\belowcaptionskip}{6pt}
\caption{Direct expansion outcomes. Each entry is OpenMLE-Evo (meta signals)
$\rightarrow$ EDL; failures are included in attempt denominators.}
\label{tab:action-outcomes}
\begin{tabular}{@{}llrrr@{}}
\toprule
Model & Operation & Attempts & Valid (\%) & Improves best (\%)\\
\midrule
Kimi K2.6 & Improve & $391\to778$ & $68.29\to87.53$ & $10.49\to19.79$\\
 & Crossover & $149\to131$ & $57.05\to90.84$ & $8.72\to28.24$\\
GLM 5.2 & Improve & $442\to876$ & $75.57\to92.47$ & $14.03\to22.83$\\
 & Crossover & $180\to104$ & $76.67\to89.42$ & $10.56\to21.15$\\
\bottomrule
\end{tabular}
\end{table}

\subsection{Case Study: Evidence-Guided Jigsaw Ensemble}
\label{app:jigsaw-case}
In Kimi K2.6 Jigsaw toxic-comment classification, repetition 0, the controller
inspects a successful TF-IDF transfer (step 11), a regressed loss modification
(step 12), and failed or regressed pseudo-label transfers (steps 13--15).
It then reads the transformer--lexical implementation from step 11 and proposes
checkpoint ensembling while preserving its TF-IDF branch and per-label fusion.

The resulting Improve child, step 17, uses step 11 as its recorded parent.
Its code saves epoch checkpoints and combines their predictions. The logs
record inference with epoch 1, 2, and 3 checkpoints, followed by blending with TF-IDF.
Step 17 is selected for final submission and achieves Grade 0.0324
(Human Rank 0.9676).

\subsection{OEC Ablations and Supporting Diagnostics}
\label{app:ablations}
All variants retain five initial Draft attempts and up to five execution slots
per round under the evaluation protocol in Appendix~\ref{app:evaluation-protocol}.

\paragraph{No groups.}
Each candidate receives a separate entry. The initial view shows up to 40
candidate cards, with pagination for additional entries; code and history
query limits are unchanged.

\paragraph{Fixed route.}
A numerical router supplies five ordered operation/source assignments.
The controller can inspect evidence, select a prefix and repetitions, and
plan modifications. Crossover permits only component transfer. New-direction
Draft is allowed only when no valid source is available.

\paragraph{Fixed evidence.}
Each round receives up to six quality-ranked exemplars and five recent history
records per direction, capped at 100,000 code characters and 60,000 history
characters. Adaptive queries are disabled.

\paragraph{Direction organization.}
\label{app:direction-diagnostics}
Figure~\ref{fig:ablation-diagnostics}a averages 66 task-runs per method,
carrying completed runs forward to 12 wall-clock hours. At that point, OEC
and No groups have 6.12 and 6.05 directions, versus 21.45 entries in the flat
interface. Grouping thus reduces the overview size with similar direction
coverage. Input tokens include all framework model usage.

\paragraph{Adaptive evidence retrieval.}
\label{app:adaptive-evidence-traces}
We compare retrieval on 292 recorded OEC states from 65 task-runs, using only
candidates available before each round. OEC inspects 1.96 complete code exemplars
and 3.00 detailed histories per round, versus 3.44 and 5.14 for fixed retrieval.
In 59/292 rounds (20.2\%), it accesses complete code or detailed history outside
the fixed bundle.
% This comparison measures evidence access at matched states; it does not replay search performance.

In Leaf Classification, fixed retrieval supplies D01--D03; OEC reads D01 and
ninth-ranked D09. The resulting transfer adds EfficientNet-B0 and horizontal-flip
feature averaging to a ResNet pipeline while retaining fold-specific PCA and
scaling. Validation log loss decreases from 0.0102228 to 0.00456734.
This case illustrates useful evidence outside the fixed bundle. Full OEC uses 2.477M tokens per task-run
versus 1.855M for Fixed evidence (33.5\% more).

\paragraph{Evidence use across directions.}
In 213 of 289 DeepSeek planning rounds with an editing target, OEC inspected
evidence outside all primary directions edited in that round. Of 197 full
code exemplars inspected from those directions, 119 became sources for the
committed experiments. In 63 of 292 rounds, OEC inspected evidence between
explicit plan drafts. In 32 of those 63 rounds it revised the substance of
the plan, excluding wording changes, schema fixes, and forced continuation.

\paragraph{Fusion and new directions in the selected lineage.}
Across 66 Full OEC runs, 55 of 1,020 post-initialization experiments fused
pipelines and 27 opened a direction. Counting repairs with their originating
experiment, 18 fusions and three new directions improved the incumbent.
Tracing the final candidates back through primary, donor, fusion, and repair
edges identified a fusion in 15 runs and a new direction in five, with two
runs in both groups. Two fusions and one new direction produced the final
candidate directly.

\subsection{Supplementary OEC Ablations}
\label{app:supplementary-ablations}
All six additional conditions use DeepSeek-V4.1-Flash with three searches
per task on 22 MLE-Lite tasks. Each search has a 12-hour sandbox budget
and an 18-hour combined model and sandbox budget. Both history-retrieval
conditions in Table~\ref{tab:ablation} and the routing and two batch-size
conditions below produced valid final submissions in all 66 task-runs.
Every accepted action that reused code in the history-retrieval comparison
selected an eligible source.

\begin{table}[H]
\centering
\small
\caption{Supplementary OEC ablations on MLE-Lite. Each entry gives the
mean $\pm$ standard deviation across three repetitions, each averaged over
22 tasks. Higher is better for both metrics.}
\label{tab:supplementary-ablations}
\begin{tabular*}{\linewidth}{@{}l@{\extracolsep{\fill}}cc@{}}
\toprule
Condition & Medal rate (\%) & Human Rank \\
\midrule
LLM routing with restricted actions & $72.73\pm3.71$ & $0.857\pm0.012$ \\
Batch size 5, repeat count 1 & $74.24\pm4.29$ & $0.848\pm0.009$ \\
Batch size 1, repeat count 1 & $74.24\pm2.14$ & $0.863\pm0.012$ \\
Four semantic checks disabled & $75.76\pm2.14$ & $0.843\pm0.005$ \\
\bottomrule
\end{tabular*}
\end{table}

\paragraph{Routing under the same action restrictions.}
We let OEC choose operations and sources under the rules used by Fixed
route. Crossover permits only component transfer, and OEC can open a
direction only when it has no valid source. After initialization it attempted
775 Improve actions and 238 transfers, with no pipeline fusions or
new-direction executions. Under these restrictions, LLM routing earned a
72.73\% medal rate and 0.857 Human Rank, compared with 69.70\% and
0.833 for numerical routing (Table~\ref{tab:ablation}).

\paragraph{Semantic admission checks.}
We logged violations of four checks and allowed the plans to proceed.
The checks cover full-code inspection, donor grounding, fusion cost, and
new-direction novelty. Budget, structure, duplicate-intent, and isolation
constraints remained active. Violations occurred in 54 of 252 planning
records linked to execution. Disabling the checks yielded the same mean
medal rate as Full OEC (75.76\%) and a lower mean Human Rank (0.843
versus 0.862).

\paragraph{Batch size and repeat count.}
Batch size caps the number of experiments OEC commits per planning round.
A cap of five matches the five candidates per generation in the evaluated
AIRA-Evo and OpenMLE-Evo configurations. With five initial Draft attempts
and one implementation per intent, caps of one and five both yielded a
74.24\% medal rate. Neither condition reached the generation limit. The
cap of one yielded a higher mean Human Rank (0.863 versus 0.848) and
used 40.1\% more tokens per task-run (3.183M versus 2.272M). In the
archived Full OEC runs, second implementations accounted for 10 of 1,020
controller-attributed executions (0.98\%).

\end{document}